\documentclass[10pt,letterpaper]{article}

\usepackage[margin=1in]{geometry}
\usepackage[T1]{fontenc}
\usepackage[utf8]{inputenc}
\usepackage{lmodern}
\usepackage{microtype}
\usepackage{graphicx}
\usepackage{subcaption}
\usepackage{booktabs}
\usepackage{multirow}
\usepackage{array}
\usepackage{amsmath}
\usepackage{amssymb}
\usepackage{mathtools}
\usepackage{amsthm}
\usepackage{xcolor}
\usepackage[round,authoryear]{natbib}
\usepackage{fancyhdr}
\usepackage[colorlinks=true,citecolor=blue!55!black,linkcolor=blue!55!black,urlcolor=blue!55!black]{hyperref}
\hypersetup{
  pdftitle={RoboMME-Tempo: Benchmarking and Mitigating Temporal Shortcuts in Robotic Memory},
  pdfauthor={Xuji Zhang}
}
\usepackage[capitalize,noabbrev]{cleveref}

\theoremstyle{plain}
\newtheorem{theorem}{Theorem}[section]
\newtheorem{proposition}[theorem]{Proposition}

\theoremstyle{definition}
\newtheorem{definition}[theorem]{Definition}

\newcommand{\tempo}{\textup{\textsc{RoboMME-Tempo}}}
\newcommand{\tdsg}{\textup{\textsc{TDSG}}}
\newcommand{\pizero}{\ensuremath{\pi_{0.5}}}
\newcommand{\cmark}{\checkmark}
\newcommand{\xmark}{$\times$}

\begin{document}
\thispagestyle{plain}

\begin{center}
  \rule{\linewidth}{1.2pt}\\[8pt]
  {\LARGE\bfseries RoboMME-Tempo: Benchmarking and Mitigating Temporal Shortcuts in Robotic Memory\par}
  \vspace{4pt}
  \rule{\linewidth}{0.5pt}\\[10pt]
  {\large\bfseries Xuji Zhang}\\[4pt]
  {\small\texttt{zhangxuji@mail.ustc.edu.cn}}
\end{center}
\vspace{6pt}

\begin{center}
  \begin{minipage}{0.90\linewidth}
    \begin{center}
      {\normalsize\bfseries Abstract}
    \end{center}
    \vspace{-4pt}
    \small
Memory-augmented robotic policies perform well on standard manipulation benchmarks, yet their ability to maintain task memory under varying execution tempos remains limited.
To quantify this behavior, we introduce \textbf{RoboMME-Tempo}, a simulated benchmark spanning 16 RoboMME tasks across 17 controlled timing conditions that varies execution cadence while preserving task event order and scripted progression, enabling direct tests of event memory against temporal shortcuts.
Evaluating eight manipulation systems reveals severe degradation in leading time-indexed policies under tempo shifts, whereas filtering or retiming perturbed memory inputs recovers most of the lost accuracy and an oracle reference stays stable, pointing to the memory interface as a primary failure source.
Diagnostic probes further show that (i) time-indexed memory relies heavily on clock-reading shortcuts, and (ii) elongated execution horizons evict early task evidence from fixed-capacity history buffers.
To address both mechanisms, we propose \textbf{Time-Decoupled State Graph (TDSG)}, which represents memory as a discrete node on a task state graph rather than a time-indexed buffer and advances state transitions with a two-frame visual judge receiving no timestamps or video clips.
On \tempo{}, \tdsg{} lifts the time-indexed \pizero{} baseline (\texttt{FrameSamp+Modul}) from 31.86\% to 64.39\% (retaining 97.7\% of its standard-tempo success), while also raising standard 800-episode RoboMME success from 46.38\% to 67.13\%.
  \end{minipage}
\end{center}
\vspace{8pt}

\section{Introduction}
\label{sec:intro}

Long-horizon manipulation requires retaining past events across multi-step interactions, including counting placements, tracking occluded objects, resolving visual references, and reproducing demonstrated paths \citep{robomme}.
Recent vision-language-action (VLA) policies augment pretrained visuomotor backbones with multi-frame buffers, recurrent states, native video contexts, or external VLM trackers \citep{pi05,memer,simplememvla,sam2act,hime}.
Yet whether these policies genuinely track \emph{what events they completed}, or largely read \emph{how long the episode has run}, remains unclear.

Existing memory benchmarks cover diverse cognitive categories at a single default control cadence \citep{robomme,mikasa,sam2act}.
Because training demonstrations and standard tests share the same default cadence, elapsed time and task progress are strongly coupled.
Across RoboMME's 1,600 training demonstrations, elapsed step alone predicts the repetition-aware subgoal at 56.4\% five-fold accuracy versus 34.3\% without time (\cref{app:premise}).
Video-context policies such as \texttt{SimpleMemVLA} report 88.25\% on standard RoboMME, close to the 90.50\% human reference \citep{simplememvla,robommeleaderboard}, without separating event memory from clock shortcuts.
Existing robustness suites perturb appearance, layout, instructions, or hardware parameters largely on Markovian tasks \citep{colosseum,liberoplus,vlaarena,liberomor,liberorig}, and initial pause-counting diagnostics \citep{memclock} have not been scaled into a full-suite, multi-axis benchmark separating temporal shortcuts from memory eviction.

\begin{figure}[t]
  \centering
  \includegraphics[width=0.98\textwidth]{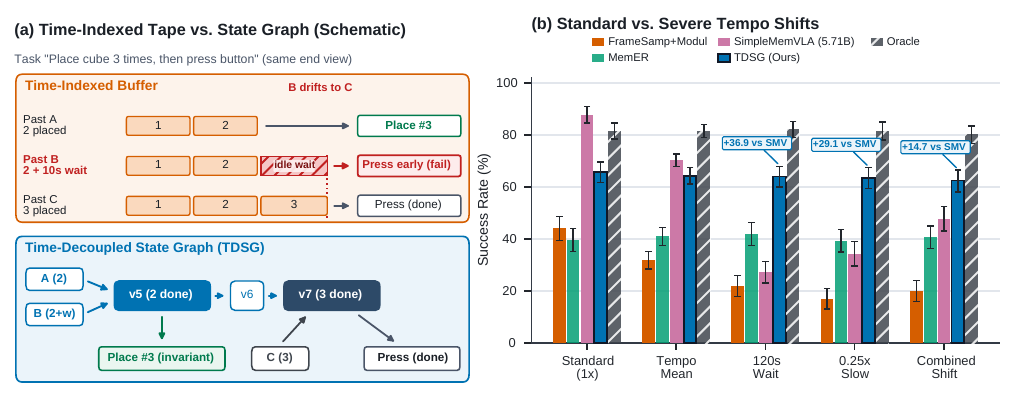}
  \caption{\textbf{Do robot policies remember what they did, or only how long it took?} (a)~Schematic illustration under fixed-tempo training: a time-indexed buffer conflates an idle wait (Past B) with an extra repetition (Past C), whereas a time-decoupled state graph maps Pasts A and B onto node $v_5$ and separates C at $v_7$ (wait duration and node indices illustrative). (b)~On \tempo{}, dominant time-indexed policies drop 12.2--17.5 pp overall and collapse under severe shifts, whereas same-backbone \tdsg{} retains 97.7\% of its standard success ($T/S$) and exceeds 5.71B \texttt{SimpleMemVLA} (SMV) by $+36.9$, $+29.1$, and $+14.7$ pp under 120\,s wait, $0.25\times$ slow, and combined shifts (blue tags show \tdsg{} minus SMV; error bars show 95\% bootstrap CIs of each point estimate).}
  \label{fig:teaser}
\end{figure}

Following three-stage benchmark, diagnosis, and mitigation studies \citep{voltbench,voxparadox,agenthijack}, we begin by constructing \textbf{RoboMME-Tempo} (\cref{fig:teaser}).
Built over all 16 RoboMME tasks, \tempo{} varies execution speed ($0.25\times$--$2\times$), inserts waiting pauses (1--120\,s), introduces stochastic stalls (0.1--2.0\,s mean duration), and applies a combined shift across 17 fixed conditions (5,440 rollouts/model).
Robot commands and scripted task elements advance along one shared executed-progress clock while wall-clock observations remain available to policy memory, preserving task semantics while decoupling elapsed time from progress.

Evaluating eight manipulation systems (including a memoryless baseline and an oracle reference) exposes a consistent vulnerability.
Leading time-indexed perceptual (\texttt{FrameSamp+Modul}) and native video (\texttt{SimpleMemVLA}) policies drop 12.21 and 17.52 pp under tempo shifts, whereas filtering or retiming perturbed memory inputs recovers 11.07 and 17.23 pp and the oracle reference remains stable ($-0.04$ pp).
Five controlled probes separate two failure mechanisms, namely \emph{clock-reading shortcuts} (clock-only \pizero{} recovers 103\% of the $1\times$ counting gap before collapsing off-cadence, timestamp scaling shifts errors in opposite directions, and action-count indexing still triggers 92\% early button presses on \texttt{PickXtimes}) and \emph{evidence eviction} (consistent with slow-side collapse on \texttt{RouteStick}).
Three tested buffer-level patches trade off across waiting and slowing, while trajectory content replacement (94\% to 23\%) indicates that policies combine visual and proprioceptive history with timing cues.

Guided by these diagnostics, we propose \textbf{Time-Decoupled State Graph (TDSG)} on \pizero{}, deriving time decoupling from graph structure via an episode-start language state graph, a two-frame visual transition judge (\texttt{Qwen3-VL-4B} LoRA) with no timestamps or video clips, node-indexed snapshots, and a policy-only action stopwatch.
On \tempo{}, \tdsg{} reaches 65.94\% standard and 64.39\% Tempo success ($T/S = 97.7\%$, drop 1.54 pp), outperforming same-backbone baselines by 21.46--32.54 pp ($+31.37$ pp over \texttt{GroundSG+QwenVL} without step rules, $+23.36$ pp over \texttt{MemER}) and exceeding 5.71B \texttt{SimpleMemVLA} under the 120\,s wait, $0.25\times$ slow, and combined conditions by $+36.9$, $+29.1$, and $+14.7$ pp (while \texttt{SimpleMemVLA} keeps a higher overall mean of 70.29\%).
On standard RoboMME (800 episodes), \tdsg{} reaches 67.13\% vs.\ 46.38\% for reproduced \texttt{FrameSamp+Modul} ($+20.65$ pp on 799 matched episodes).
Component ablations across 59,840 rollouts confirm that grounded node sentences and entry-snapshot judging are the primary drivers of these gains ($-29.88$ and $-23.50$ pp when removed).

In summary, this paper makes three contributions:
\begin{itemize}
  \setlength{\topsep}{3pt}
  \setlength{\partopsep}{0pt}
  \setlength{\itemsep}{3pt}
  \setlength{\parskip}{0pt}
  \item We introduce \textbf{RoboMME-Tempo} (16 RoboMME tasks $\times$ 17 timing conditions, 5,440 rollouts/model) and evaluate eight manipulation systems with oracle and memory-filtering controls (\S\ref{sec:benchmark}--\ref{sec:eval}).
  \item We run five mechanistic probes separating clock-reading shortcuts from evidence eviction and analyzing why buffer-level patches trade off across tempo axes (\S\ref{sec:diagnosis}).
  \item We propose \textbf{TDSG} on \pizero{}, validating tempo robustness, severe-shift gains on specific extreme conditions, standard 800-episode RoboMME performance, and component ablations (\S\ref{sec:method}).
\end{itemize}

\section{Related Work}
\label{sec:related}

\begin{table}[t]
  \caption{\textbf{Comparison of robotic memory and robustness benchmarks.} \emph{Mem.} marks non-Markovian memory tasks. \emph{Tempo Axes} denotes rhythm shifts preserving event semantics. \emph{Or./Iso.} indicates paired oracle and memory-isolation controls. \emph{Real} indicates hardware evaluation.}
  \label{tab:bench-comp}
  \centering
  \scriptsize
  \renewcommand{\arraystretch}{0.95}
  \setlength{\tabcolsep}{3.0pt}
  \resizebox{\textwidth}{!}{%
  \begin{tabular}{@{}llcccccc@{}}
    \toprule
    \textbf{Benchmark} & \textbf{Base} & \textbf{Mem.} & \textbf{Perturbation Focus} & \textbf{Tempo Axes} & \textbf{Or./Iso.} & \textbf{Scale} & \textbf{Real} \\
    \midrule
    RoboMME \citep{robomme} & ManiSkill3 & \cmark & Clean long-horizon memory & \xmark & \cmark/\xmark & 800 ep/m & \cmark \\
    RoboMME OOD/Plus \citep{robommeood,robommeplus} & RoboMME & \cmark & Count/geom.\ OOD; scene shifts & \xmark & \cmark/\xmark & 320 / 800 ep & \xmark \\
    RoboMME-Interf. \citep{robommeinterference} & RoboMME & \cmark & Distractor episode injection & \xmark & \xmark/\xmark & 9 video tasks & \xmark \\
    \midrule
    THE COLOSSEUM \citep{colosseum} & RLBench & \xmark & 14 visual, layout, physics shifts & \xmark & \xmark/\xmark & 20 tasks & \cmark \\
    LIBERO-Plus \citep{liberoplus} & LIBERO & \xmark & 7 visual/spatial/lang axes & \xmark & \xmark/\xmark & 10,030 tasks & \xmark \\
    LIBERO-PRO \citep{liberopro} & LIBERO & \xmark & 4 perturbation dimensions & \xmark & \xmark/\xmark & 4 suites & \xmark \\
    VLA-Arena \citep{vlaarena} & LIBERO & \xmark & Safety, distractors, visual/lang & \xmark & \xmark/\xmark & 170 tasks & \cmark \\
    LIBERO-MOR \citep{liberomor} & LIBERO & \xmark & 22 multimodal shifts & Delay/freq. & \xmark/\xmark & 200/cond & \xmark \\
    LIBERO-RIG \citep{liberorig} & LIBERO & \xmark & 11 hardware/rig axes & Delay/freq. & \xmark/\xmark & 500/cond & \xmark \\
    \midrule
    RoboLiveMem \citep{robolivemem} & MuJoCo/ManiSkill & \cmark & Async thinking while world moves & Latency & \xmark/\xmark & 34k (16 m) & \xmark \\
    RoboClock \citep{roboclock} & Isaac Sim & \xmark & Explicitly time-bounded goals & Deadlines & \xmark/\xmark & 60 tasks & \xmark \\
    \citet{memclock} (diag.) & RoboMME & \cmark & Pauses and fidgets (2 main + ext.) & Wait/fidget & \xmark/\cmark & 50/cell & \xmark \\
    \midrule
    \textbf{RoboMME-Tempo (Ours)} & \textbf{RoboMME} & \textbf{\cmark} & \textbf{Wait, Speed ($0.25$--$2\times$), Stut.} & \textbf{All 3+Comb.} & \textbf{\cmark/\cmark} & \textbf{5,440/m} & \textbf{\xmark} \\
    \bottomrule
  \end{tabular}}
\end{table}

\subsection{Memory-Augmented Robotic Manipulation Policies}
\label{sec:rel-policies}

Foundation VLA policies such as \pizero{} \citep{pi05} support four memory families \citep{robomme}.
\emph{Perceptual memory} caches multi-frame tokens via uniform sampling (\texttt{FrameSamp}), change pruning (\texttt{TokenDrop}), or visual foundation memory banks such as \texttt{SAM2Act} \citep{sam2act}.
Separately, \texttt{RecallFlow} \citep{recallflow} uses episodic memory to construct source distributions for generative robot policies.
\emph{Recurrent memory} compresses history into fast weights via test-time training (\texttt{TTT}, \texttt{T}$^2$\texttt{Mem}; \citealp{robomme,t2mem}).
\emph{Video and multimodal context models} feed extended visual histories directly to large multimodal backbones, including timestamped video streams in \texttt{SimpleMemVLA} \citep{simplememvla} and episode-level multimodal context in \texttt{PonderPounce} \citep{ponderpounce}.
\emph{Symbolic and hierarchical event trackers} delegate progress tracking to external VLMs or keyframe retrieval, represented by \texttt{GroundSG+QwenVL} \citep{robomme}, \texttt{MemER} \citep{memer}, and \texttt{HiMe} \citep{hime}.

\texttt{HiMe} \citep{hime} tracks task progress using a working-memory sentry and planner conditioned on recent multi-frame observations.
Our \tdsg{} transition judge instead compares only the current image with a stored node-entry snapshot and receives no timestamps or video clips; we compare this two-frame judge with a four-frame recent-history variant inspired by \texttt{HiMe} in \S\ref{sec:ablations}.
By contrast, \texttt{TFP} \citep{tfp} and \texttt{Chronos Policy} \citep{chronos} incorporate physical time into policy memory for timing-sensitive skills, highlighting the trade-off between tempo invariance and explicit timing studied in our ablations.

\subsection{Robustness and Temporal Benchmarks for Robot Policies}
\label{sec:rel-bench}

Clean memory benchmarks (\texttt{MemoryBench} \citealp{sam2act}, \texttt{MIKASA-Robo} \citealp{mikasa}, \texttt{RoboMME} \citealp{robomme}) test history dependence, while RoboMME OOD/Plus \citep{robommeood,robommeplus} and \texttt{RoboMME-Interference} \citep{robommeinterference} shift counts, geometry, or distractors at a fixed default cadence (\cref{tab:bench-comp}).
Robustness suites (\texttt{THE COLOSSEUM} \citealp{colosseum}, \texttt{LIBERO-Plus} \citealp{liberoplus}, \texttt{LIBERO-PRO} \citealp{liberopro}, \texttt{VLA-Arena} \citealp{vlaarena}, \texttt{RobustVLA} \citealp{robustvla}, \texttt{LIBERO-MOR} \citealp{liberomor}, \texttt{LIBERO-RIG} \citealp{liberorig}) vary visual, spatial, language, and hardware axes primarily on Markovian tasks.
Closer to timing, \texttt{RoboLiveMem} \citep{robolivemem} evaluates asynchronous reasoning while the environment evolves, \texttt{VLALagBench} \citep{vlalagbench} measures VLA inference latency, \texttt{RoboClock} \citep{roboclock} tests explicit deadlines, \texttt{The Temporal Trap} \citep{temporaltrap} inspects visual encoder temporal entanglement, and \citet{sail,demospeedup} study faster-than-demonstration execution.
Most closely related, \citet{memclock} exposed pause- and fidget-induced counting errors on two main RoboMME tasks (plus extensions) and introduced idle-frame filtering, timestamp edits, and event re-indexing.
Yet prior suites either omit episodic memory, omit speed scaling and stuttering, or lack paired oracle and memory-filtering controls across a full cognitive memory suite.

\subsection{State Machines, Cognitive Maps, and Event-Driven Memory}
\label{sec:rel-automata}

Representing memory via history equivalence classes builds on Myhill-Nerode automata \citep{nerode1958}, stutter-invariant temporal logic \citep{lamport1983,peled1997}, and predictive state representations \citep{littman2001psr}.
Reward machines \citep{rewardmachines,noisyrm} and clone-structured cognitive graphs \citep{cscg,cogmaptransformer} factor non-Markovian tasks into discrete event-driven states.
Recent systems also use explicit discrete structure or visual progress estimators in complementary settings, including multi-agent finite-state workflows (\texttt{MetaAgent}, \citealp{metaagent}), role-playing state machines (\texttt{CFSM}, \citealp{cfsm}), visual predicates for planning (\texttt{VisualPredicator}, \citealp{visualpredicator}), visual value estimation (\texttt{GVL}, \citealp{gvl}), and offline automaton extraction (\texttt{ENAP}, \citealp{enap}).
We adapt this state-equivalence perspective into a closed-loop visuomotor memory architecture with two-frame visual transition judging and evaluate which components drive robustness.

\section{The RoboMME-Tempo Benchmark}
\label{sec:benchmark}

We formalize history-dependent control (\S\ref{sec:prelim}), define tempo perturbations and invariance (\S\ref{sec:tempo-def}), and present benchmark construction, protocol, and validity checks (\S\ref{sec:construction}).

\subsection{Preliminary}
\label{sec:prelim}

A history-dependent manipulation task $\ell \in \mathcal{D}$ is a POMDP $(\mathcal{S}, \mathcal{O}, \mathcal{A}, \mathcal{T})$ with physical states $\mathcal{S}$, front/wrist RGB plus proprioception $\mathcal{O}$, continuous actions $\mathcal{A}$, and dynamics $\mathcal{T}$.
At control step $t = 0, 1, \dots$, a policy observes $o_t \in \mathcal{O}$, updates memory $m_t = \Phi(h_t)$ over the available interaction history $h_t = (o_0, a_0, \dots, o_t)$, and predicts an action chunk $a_t \sim \pi(\cdot \mid o_t, m_t, \ell)$ executing its first $H_{\text{exec}} = 16$ executed action units before the next query.
Episodes terminate upon completion, failure, or timeout threshold $T_{\max}$, returning $R(\text{ep} \mid \ell, (\mathcal{S}, \mathcal{O}, \mathcal{A}, \mathcal{T})) \in \{0, 1\}$.
All 16 tasks inherit RoboMME's non-Markovian design \citep{robomme} in ManiSkill3 \citep{maniskill3} (\cref{app:benchmark}).

\subsection{Tempo Perturbations and Invariance}
\label{sec:tempo-def}

Standard benchmarks evaluate $\mathbb{E}_{\ell \in \mathcal{D}}[R(\text{ep} \mid \ell, \tau_{\text{std}})]$ at the default control cadence where wall-clock step $t$ matches executed action progress $u(t) = t$.
Practical deployments distort this cadence via interruptions, speed caps, acceleration, and compute stalls \citep{rtc,vlalagbench}.
Following the single-axis perturbation methodology of \citet{kagebench} and \citet{agenthijack}, a \textbf{tempo perturbation} $\tau \in \mathcal{C}_{\text{pert}}$ defines a non-decreasing schedule $t \mapsto u(t) \in \mathbb{R}_{\ge 0}$ mapping control steps to executed action progress while preserving task semantics, layouts, and event order.

Under $\tau$, robot commands (holding the prior joint target when $u(t)$ pauses, or linearly interpolating $s$ action steps per control step at speed $s$) and all scripted RoboMME task elements (moving cubes, swaps, highlights) stay synchronized to $\lfloor u(t) \rfloor$, while physics steps continuously and every wall-clock observation $o_t$ remains available to default memory operators $\Phi$ (different architectures may filter or subsample this stream).
We define \textbf{tempo robustness} as the equal-weight average over the 16 perturbed conditions $\mathbb{E}_{\tau \in \mathcal{C}_{\text{pert}},\, \ell \in \mathcal{D}}[R(\text{ep} \mid \ell, \tau)]$ and formalize memory invariance below.

\begin{definition}[Tempo-Invariant Memory]
\label{def:invariance}
Let $h_t$ and $h'_{t'}$ traverse identical task events to the same executed progress $u(t) = u'(t')$, differing only by $\tau \in \mathcal{C}_{\text{pert}}$.
A memory operator $\Phi$ is \emph{tempo-invariant} if $\Phi(h_t) = \Phi(h'_{t'})$ for all such pairs, regardless of wall-clock durations $t$ and $t'$.
\end{definition}

Because scripted task logic depends on $u(t)$ while wall time $t$ varies independently, comparing $\tau_{\text{std}}$ with $\tau \in \mathcal{C}_{\text{pert}}$ tests temporal sensitivity; we pair this with demonstration replays, oracle controls, and memory-input filtering to separate memory effects from low-level dynamics.

\subsection{Construction, Protocol, and Validity Verification}
\label{sec:construction}

\begin{figure}[t]
  \centering
  \includegraphics[width=0.56\textwidth]{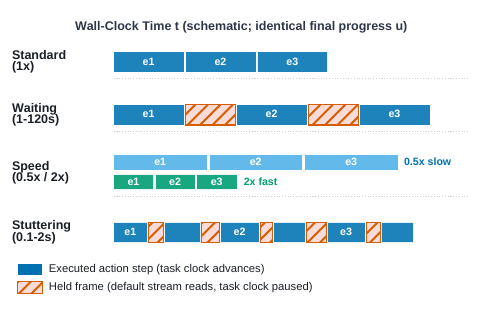}
  \caption{\textbf{Schematic of execution-rhythm perturbations in \tempo{}.} Waiting, speed scaling, and stuttering vary wall-clock duration (bar widths illustrative, not to scale; the combined condition merges all three) while keeping event sequences and scripted task clocks synchronized to executed progress $u(t)$.}
  \label{fig:factors}
\end{figure}

\paragraph{Perturbation Families and Suite.}
\tempo{} wraps all 16 RoboMME tasks across \emph{Counting}, \emph{Permanence}, \emph{Reference}, and \emph{Imitation} (four tasks per suite; full task list in \cref{tab:app-pertask}) under 17 fixed conditions (\cref{fig:factors} illustrates the three base families).
Besides Standard ($1\times$), 16 perturbed conditions span four families.
(a)~\textbf{Waiting} (5 levels of 1, 3, 10, 30, and 120\,s at 20\,Hz) inserts two equal holds on the 177/320 episodes with at least two interior subgoals, and one hold on the remaining 143/320 episodes (107 with one interior subgoal anchored 0--20 executed steps after subgoal completion, and 36 with no interior subgoal anchored 20--40 executed steps after execution starts).
(b)~\textbf{Speed Scaling} (5 levels of $0.25\times, 0.5\times, 0.75\times, 1.33\times, 2\times$) models cautious speed caps and faster execution \citep{sail,demospeedup}, capped at $2\times$ for replay solvability.
(c)~\textbf{Stuttering} (5 levels of exponential stalls arriving every 2\,s on average with mean duration 0.1--2.0\,s, adding $\approx 5\%$--$100\%$ wall time) models compute or network jitter.
(d)~\textbf{Combined} merges a 10\,s wait, $0.5\times$ speed, and 0.5\,s mean stutter.

\paragraph{Split, Budget, and Statistics.}
A fixed stratified test set samples 20 base episodes per task (10 easy, 5 medium, 5 hard), giving 320 base episodes $\times$ 17 conditions = \textbf{5,440 rollouts/model}, seeded by \texttt{(task, episode, family)}.
Every rollout uses a common timeout threshold of \textbf{1,300 executed action units} (excluding held steps from the timeout counter), and all evaluated policies are trained on standard-tempo demonstrations without retraining on the test tempo perturbations.
We report Standard $S$ (320 ep), Tempo mean $T$ (equal-weight mean of 16 perturbed conditions, 5,120 ep), retention $T/S$, paired drop $D = S - T$ (pp), flip rate, and rank correlations ($\rho$, $\tau_b$).
For \tempo{} metrics and pairwise comparisons, 95\% confidence intervals use 10,000 paired within-task shared bootstrap resamples; standard 799-episode and validation paired comparisons use $1.96 \times \text{SE}$, and offline remaining-step diagnostics use period-stratified demonstration resampling (\cref{app:benchmark,app:method}).

\paragraph{Validity Verification.}
Four checks verify protocol integrity (\cref{app:benchmark}).
(i)~Deterministic XLA zero-intensity wrapping matches unwrapped rollouts bit-identically on checked episodes.
(ii)~All 544 benchmark replays (32 fixed demonstrations across 17 conditions, 2/task) succeeded. Across all 704 protocol-checker runs (adding five extra settings: zero-intensity, $1.5\times$, $2.5\times$, $3\times$, and $4\times$), 688/704 succeeded overall, with probe speeds $2.5\times$, $3\times$, and $4\times$ dropping to 31/32, 28/32, and 21/32 (grounding our $2\times$ ceiling), while the independent protocol checker passed all 704/704 runs with zero invariant violations.
(iii)~\texttt{GroundSG+Oracle} maintains stable aggregate accuracy across all 17 conditions.
(iv)~\emph{Perturbed-frame exclusion} (\emph{w/o perturbed frames}, adapting idle-frame filtering and timestamp retiming from \citealp{memclock}) runs the same physical perturbations while withholding held frames from memory, resampling slowed histories at $1\times$ action cadence, and restoring sped-up timestamps (changing both frame sampling and temporal features).

\section{Benchmarking Existing Memory-Augmented Policies}
\label{sec:eval}

\subsection{Experimental Setup}
\label{sec:eval-setup}

\begin{table}[t]
  \caption{\textbf{Main benchmark results on \tempo{}} (success \%, 320 base ep $\times$ 17 conditions = 5,440 rollouts/row, GPU Vulkan; three indented exclusion rows share standard $S$ with their parent row, giving 64,320 distinct rollouts across 12 rows). Wait and Stut average 5 levels, Slow averages 3, and Fast averages 2. Paired drop $D = S - T$ (pp) uses 10,000-resample shared within-task 95\% bootstrap CIs. Indented rows apply perturbed-frame exclusion or remove hardcoded step rules.}
  \label{tab:tempo-main}
  \centering
  \scriptsize
  \setlength{\tabcolsep}{3.6pt}
  \resizebox{\textwidth}{!}{%
  \begin{tabular}{@{}llccccccccc@{}}
    \toprule
    \textbf{Model} & \textbf{Memory Family} & \textbf{Std $S$} & \textbf{Wait} & \textbf{Slow} & \textbf{Fast} & \textbf{Stut} & \textbf{Combo} & \textbf{Tempo $T$} & \textbf{Drop $D$ [95\% CI]} & \textbf{Ret.} \\
    \midrule
    \pizero{} \citep{pi05} & No memory & 15.94 & 17.44 & 17.81 & 15.63 & 16.38 & 17.81 & 16.97 & $-1.04$ [$-2.73$, $+0.74$] & 106.5\% \\
    \texttt{FrameSamp+Modul} & Perceptual (time) & 44.06 & 30.31 & 28.02 & 40.00 & 34.81 & 20.00 & 31.86 & $+12.21$ [$+9.14$, $+15.37$] & 72.3\% \\
    \quad $\llcorner$ w/o perturbed frames & \emph{isolation control} & 44.06 & 43.25 & 44.27 & 41.72 & 41.81 & 45.31 & 42.93 & $+1.13$ [$-0.94$, $+3.24$] & 97.4\% \\
    \texttt{TokenDrop+Modul} & Perceptual (change) & 35.63 & 35.88 & 28.44 & 34.06 & 33.06 & 25.00 & 32.70 & $+2.93$ [$+0.02$, $+5.86$] & 91.8\% \\
    \texttt{TTT+Expert} & Recurrent & 18.13 & 18.25 & 15.21 & 19.69 & 18.06 & 16.25 & 17.68 & $+0.45$ [$-2.01$, $+2.85$] & 97.5\% \\
    \quad $\llcorner$ w/o perturbed frames & \emph{isolation control} & 18.13 & 20.06 & 20.42 & 19.22 & 19.56 & 17.81 & 19.73 & $-1.60$ [$-3.46$, $+0.29$] & 108.8\% \\
    \texttt{GroundSG+QwenVL} & Symbolic & 36.88 & 36.50 & 34.90 & 33.44 & 33.31 & 33.75 & 34.65 & $+2.23$ [$+0.53$, $+3.98$] & 94.0\% \\
    \quad $\llcorner$ w/o step rules & \emph{no step patch} & 34.06 & 34.25 & 34.17 & 31.09 & 31.63 & 34.38 & 33.03 & $+1.04$ [$-0.41$, $+2.48$] & 97.0\% \\
    \texttt{MemER} \citep{memer} & Keyframe + SG & 39.69 & 41.69 & 40.63 & 41.56 & 40.50 & 40.63 & 41.04 & $-1.35$ [$-3.71$, $+1.00$] & 103.4\% \\
    \texttt{SimpleMemVLA} (5.71B) & Native video & 87.81 & 66.06 & 60.94 & 81.09 & 80.31 & 47.81 & 70.29 & $+17.52$ [$+15.27$, $+19.73$] & 80.0\% \\
    \quad $\llcorner$ w/o perturbed frames & \emph{isolation control} & 87.81 & 88.44 & 87.19 & 86.41 & 87.50 & 86.25 & 87.52 & $+0.29$ [$-1.31$, $+1.82$] & 99.7\% \\
    \midrule
    \texttt{GroundSG+Oracle} & Control reference & 81.56 & 81.75 & 81.77 & 79.38 & 82.50 & 80.31 & 81.60 & $-0.04$ [$-1.86$, $+1.78$] & 100.0\% \\
    \bottomrule
  \end{tabular}}
\end{table}

We evaluate eight published manipulation systems without retraining across RoboMME's memory families (\cref{tab:tempo-main}), spanning memoryless \pizero{} \citep{pi05}, time-indexed \texttt{FrameSamp+Modul}, change-pruned \texttt{TokenDrop+Modul}, recurrent \texttt{TTT+Expert}, symbolic \texttt{GroundSG+QwenVL}, keyframe-based \texttt{MemER} \citep{memer}, native video-context \texttt{SimpleMemVLA} (5.71B released checkpoint \texttt{yinchenghust/\allowbreak simplememvla\_robomme}; \citealp{simplememvla}), and the \texttt{GroundSG+Oracle} reference.
Four paired sub-rows apply perturbed-frame exclusion (\texttt{FrameSamp+Modul}, \texttt{TTT+Expert}, \texttt{SimpleMemVLA}) and remove RoboMME's hardcoded evaluation step-count rules from \texttt{GroundSG+QwenVL} (which hold subgoal updates for 90 steps on two tasks and 100, 250, or 0 steps depending on prior state on \texttt{ButtonUnmaskSwap}).
All evaluations use GPU Vulkan rendering; minor crash guards for \texttt{TTT+Expert} (beyond 4,096 frames) and \texttt{MemER} (short strided windows) are documented in \cref{app:benchmark}.

\begin{figure}[t]
  \centering
  \includegraphics[width=0.98\textwidth]{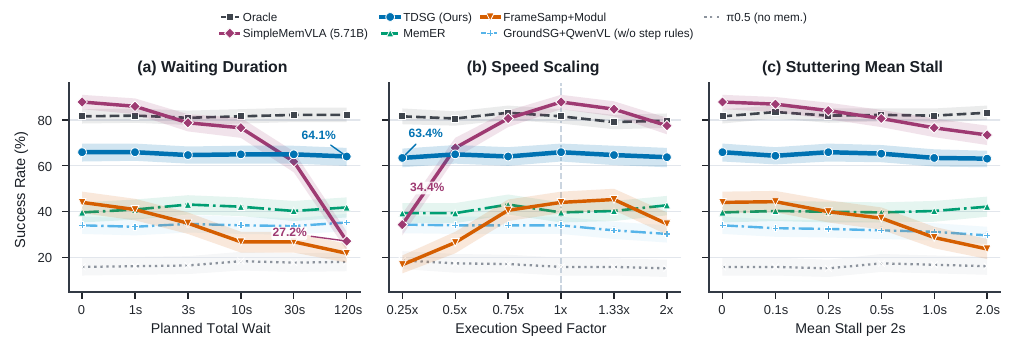}
  \caption{\textbf{Performance across perturbation severity levels on \tempo{}} (16-task mean with 95\% bootstrap CIs, 320 ep/point). The light-blue curve plots \texttt{GroundSG+QwenVL} without hardcoded step rules (\cref{tab:app-ws,tab:app-speed}); \tdsg{} (\S\ref{sec:method}) is included for reference. Time-indexed perceptual and native-video models decay steeply under waiting, slowing, and stuttering, whereas \texttt{GroundSG+Oracle} and \tdsg{} remain stable.}
  \label{fig:curves}
\end{figure}

\subsection{Main Results and Analysis}
\label{sec:eval-results}

\Cref{tab:tempo-main} summarizes 64,320 distinct baseline and control rollouts, and \cref{fig:curves} plots severity curves alongside \tdsg{} (per-level tables in \cref{app:full}).

\paragraph{Degradation in dominant time-indexed models.}
Both leading time-indexed models drop sharply across every axis, with \texttt{FrameSamp+Modul} falling from 44.06\% to 31.86\% ($D = 12.21$ pp [9.14, 15.37], $T/S = 72.3\%$, 37.3\% flip rate) and 5.71B \texttt{SimpleMemVLA} dropping from 87.81\% to 70.29\% ($D = 17.52$ pp [15.27, 19.73], $T/S = 80.0\%$, 22.1\% flip rate).
Under extreme conditions, \texttt{SimpleMemVLA} falls to 27.19\% at 120\,s wait, 34.38\% at $0.25\times$ slow, and 47.81\% combined, while \texttt{FrameSamp+Modul} hits 20.00\% combined and 16.88\% at $0.25\times$.
Degradation cannot be explained by fixed-window overflow alone, because \texttt{SimpleMemVLA} also drops 6.72 pp [3.8, 9.7] under speedup despite \emph{shorter} trajectories (and already loses 9.06 pp at a 3\,s wait).

\paragraph{Memory inputs versus low-level control.}
\texttt{GroundSG+Oracle} stays stable in aggregate across all 17 conditions (81.56\% to 81.60\%, $D = -0.04$ [$-1.86$, $+1.78$], 3.7\% flip rate), and memoryless \pizero{} shows no aggregate drop (15.94\% to 16.97\%, $D = -1.04$ [$-2.73$, $+0.74$]).
Filtering or retiming perturbed memory inputs under the same physical perturbations recovers $+11.07$ pp [8.91, 13.26] on \texttt{FrameSamp+Modul} (to 42.93\%, $D = 1.13$ [$-0.94$, $+3.24$]) and $+17.23$ pp [15.55, 18.89] on \texttt{SimpleMemVLA} (to 87.52\%, $D = 0.29$ [$-1.31$, $+1.82$], reducing speedup drop from 6.72 to 1.41 pp).
Together with the demonstration replay checks, these controls implicate memory inputs as a primary contributor to the observed degradation, while faster execution can still alter closed-loop tracking (\S\ref{sec:method-arch}).

\paragraph{Symbolic stability and ranking reversals.}
Symbolic trackers resist tempo shifts at lower standard accuracy, with \texttt{MemER} staying stable (39.69\% to 41.04\%, $D = -1.35$ [$-3.71$, $+1.00$]) and \texttt{GroundSG+QwenVL} without step rules showing a small non-significant drop (34.06\% to 33.03\%, $D = 1.04$ [$-0.41$, $+2.48$]).
The drop for \texttt{GroundSG+QwenVL} was 2.23 pp [0.53, 3.98] with RoboMME's step rules and 1.04 pp [$-0.41$, $+2.48$] without them (paired difference $+1.19$ [0.29, 2.19] pp).
Across the eight main systems, Standard and Tempo rankings correlate at Spearman $\rho = 0.833$ ($\tau_b = 0.714$), with two ranking reversals yielding nonzero Tempo contrasts: \texttt{FrameSamp+Modul} trails \texttt{MemER} under Tempo ($-9.18$ pp [$-13.44$, $-4.88$]) after leading numerically under Standard ($+4.38$ [$-1.88$, $+10.63$]), and \texttt{SimpleMemVLA} shifts from leading \texttt{Oracle} ($+6.25$ [1.9, 10.6]) to trailing it ($-11.31$ pp [$-14.4$, $-8.3$]).

\paragraph{Low-starting baselines, change pruning, and server stochasticity.}
Not every non-symbolic baseline drops sharply in aggregate.
\texttt{TTT+Expert} starts from low initial success (18.13\%, 2.19 pp above \pizero{}) with no aggregate drop ($D = 0.45$ [$-2.01$, $+2.85$]), though perturbed-frame exclusion raises its Tempo mean by $+2.05$ pp [0.68, 3.48].
\texttt{TokenDrop+Modul} resists waiting (35.88\%) by pruning static frames yet drops overall ($D = 2.93$ [0.02, 5.86]) with drops of 7.19 pp on slowing and 10.63 pp on combined shifts.
We report aggregate success for \texttt{SimpleMemVLA} because repeated rollouts can differ with server request order (5/88 flips on untriggered waiting episodes and 133/1,360 flips on repeated counting runs; \cref{app:benchmark}), whereas \texttt{FrameSamp+Modul} exhibits zero flips on untriggered waiting episodes.

\section{Mechanistic Diagnosis of Temporal Memory Failures}
\label{sec:diagnosis}

\subsection{Fixed-Tempo Shortcut Premise}
\label{sec:diag-premise}

We formalize why fixed-tempo imitation cannot separate event tracking from clock reading (proof in \cref{app:proofs}).

\begin{proposition}[Temporal Shortcut Indistinguishability]
\label{prop:shortcut}
If training demonstrations follow a fixed tempo such that discrete task progress satisfies $z_t = f(t)$ almost surely, then for any event-tracking policy $\pi^*(a \mid o_t, z_t)$, the clock-reading policy $\tilde{\pi}(a \mid o_t, t) = \pi^*(a \mid o_t, f(t))$ achieves identical expected behavior-cloning loss.
On counting tasks executed at near-constant demonstration rate where stopping depends on inferred progress, speed scaling $s > 0$ causes $\tilde{\pi}$ to infer $f(t)$ instead of $f(s t)$, predicting under-execution for $s < 1$ and excess repetitions for $s > 1$.
\end{proposition}

Five-fold step-only prediction on RoboMME's 1,600 training demos supports the availability of temporal cues (\cref{tab:app-premise}).
Elapsed step alone predicts the repetition-aware subgoal at 56.4\% vs.\ 34.3\% without time ($+22.1$ pp), reaching 82.3\% on Reference and 90.2\%--96.8\% on \texttt{StopCube}, \texttt{VideoPlaceButton}, and \texttt{VideoPlaceOrder}.
Across the 16 tasks, per-task step predictability correlates weakly and negatively with \texttt{FrameSamp+Modul}'s absolute drop (Pearson $r = -0.248$, Spearman $\rho = -0.202$; \cref{app:premise}), so causal attribution requires controlled probes.

\subsection{Controlled Behavioral and Counterfactual Probes}
\label{sec:diag-probes}

\begin{figure}[t]
  \centering
  \includegraphics[width=0.98\textwidth]{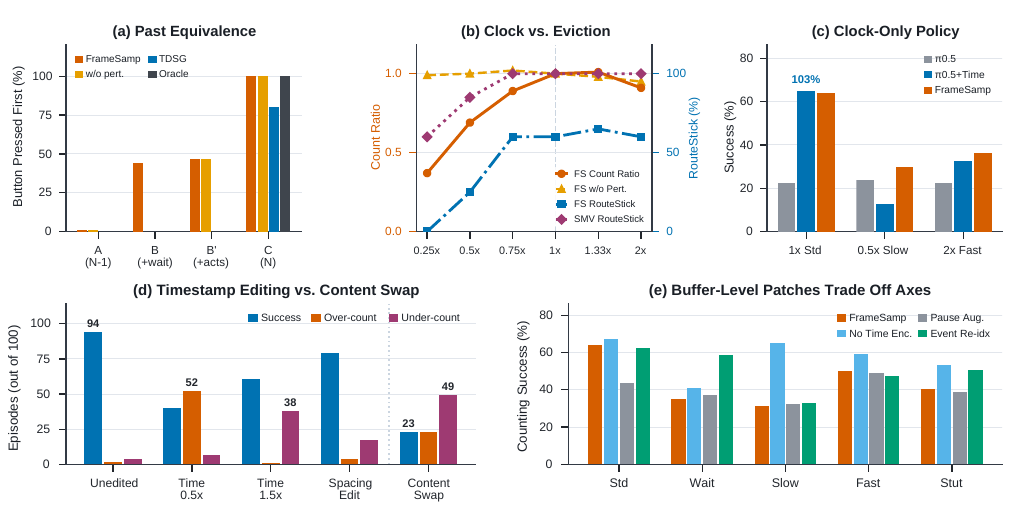}
  \caption{\textbf{Mechanistic probes of temporal failures.} Controlled interventions (a)~test past-equivalence classes $(A, B, B', C)$ over 100 demonstration-derived groups (button press is erroneous on $A, B, B'$ and correct on $C$), (b)~compare counting ratios with slow-only \texttt{RouteStick} collapse, (c)~show clock-only \pizero{} recovers 103\% of the $1\times$ counting gap before collapsing off-cadence, (d)~shift counting errors in opposite directions via timestamp scaling alongside content replacement (remaining counts are unfinished or non-count failures), and (e)~compare buffer-level patches across axes.}
  \label{fig:analysis}
\end{figure}

\paragraph{Probing Setup.}
Four interventions probe Counting and Imitation (\cref{fig:analysis}a--d; numerical tables in \cref{tab:app-probes-ab,tab:app-probes-ce}), namely
(1)~100 past-equivalence groups constructed from training demonstrations of \texttt{PickXtimes} and \texttt{SwingXtimes} ending in identical views across \textbf{A} ($N-1$ repetitions), \textbf{B} ($N-1$ plus a hold matching $N$'s wall time), \textbf{B$'$} ($N-1$ subdivided to match $N$'s \emph{action count}), and \textbf{C} ($N$ repetitions, the sole button-press state);
(2)~a six-speed sweep ($0.25\times$--$2\times$) logging counting ratios and \texttt{RouteStick} success;
(3)~clock-only \pizero{} replacing visual history with an elapsed-time scalar on Counting; and
(4)~fixed-buffer timestamp editing plus cross-trajectory content replacement on 100 \texttt{FrameSamp+Modul} counting episodes.

\paragraph{Matched-history probes.}
In \cref{fig:analysis}a, \texttt{GroundSG+Oracle} presses the button first on 0/0/0/100\% of $(A, B, B', C)$, whereas \texttt{FrameSamp+Modul} presses prematurely on 44\% of $B$ (86\% on \texttt{SwingXtimes}) and 47\% of $B'$ (92\% on \texttt{PickXtimes}), erring on at least one of $B$ or $B'$ in 89/100 groups (union 89, intersection 2).
Perturbed-frame exclusion removes errors on $B$ (44\% to 0\%) yet leaves $B'$ unchanged (47\% overall, 92\% on \texttt{PickXtimes}), showing that action-count indexing replaces a wall clock with an action odometer.
By contrast, \tdsg{} (\S\ref{sec:method}) triggers 0/100 premature presses across $A$, $B$, and $B'$, preserves identical node and stopwatch states between $B$ and $A$ in all 100 groups, and presses first on 80/100 of $C$ (with 19 continuing and 1 undecided).

\paragraph{Counting under speed changes and eviction.}
Across speeds (\cref{fig:analysis}b), \texttt{FrameSamp+Modul} under-counts monotonically as execution slows, with completed-to-target ratio over valid episodes dropping from 1.00 ($1\times$) to 0.89 ($0.75\times$), 0.69 ($0.5\times$), and 0.37 ($0.25\times$, 32/40 under-counts), while exclusion restores 0.99--1.02.
On \texttt{RouteStick}, success falls sharply on the slow side (\texttt{FrameSamp+Modul} 60\% to 25\% to 0\%, \texttt{SimpleMemVLA} 100\% to 85\% to 60\%) while staying stable at $1.33\times$ and $2\times$ (60--65\% and 100\%), a pattern consistent with \emph{evidence eviction} from fixed-capacity buffers.
Two subtleties qualify this pattern: $2\times$ counting yields mixed errors for \texttt{FrameSamp+Modul} (12 over, 7 under, ratio 0.91, since RoboMME terminates on the first extra repetition), while \texttt{SimpleMemVLA} under-counts at $0.25\times$ (15 under, 5 over; mean ratio 0.78 on 30 valid episodes, 0.69 over all 40) yet rarely errs on $B'$ (2\%).

\paragraph{Timestamp and content interventions.}
In \cref{fig:analysis}c, clock-only \pizero{} reaches 65.0\% on Counting at $1\times$ (recovering 103\% of the gap from \pizero{} 22.5\% to \texttt{FrameSamp+Modul} 63.8\%) before collapsing to 12.5\% ($0.5\times$) and 32.5\% ($2\times$).
Keeping the cached history sampling rule fixed on 100 counting episodes (\cref{fig:analysis}d), scaling temporal encodings alone drops unedited 94\% (2 over, 4 under) to 40\% with 52 over-counts at $\times 0.5$ (and 1 non-count failure), 61\% with 38 under-counts at $\times 1.5$, and 79\% (17 under-counts) under altered spacing, shifting errors in opposite directions with asymmetric magnitude.
Replacing cached frames and proprioception with another demonstration's half-speed trajectory at fixed timestamps drops accuracy from 94\% to 23\% (23 over, 49 under, 5 non-count failures), indicating that policies combine visual-proprioceptive history with timing cues rather than reading time in isolation.

\subsection{Pilot Mitigation and Limits of Buffer-Level Patches}
\label{sec:diag-patches}

We test three patches on \texttt{FrameSamp+Modul} across Counting (\cref{fig:analysis}e; \cref{tab:app-probes-ce}e): removing time encodings, adding training pauses, or applying gripper-contact event re-indexing \citep{memclock}.
Each patch exhibits clear trade-offs across axes.
Removing time encodings improves slowing (65.0\% vs.\ 31.3\%) but leaves waiting low (40.8\%) as static frames fill the 32-frame buffer; pause augmentation lowers standard accuracy (63.8\% to 43.8\%) while remaining low under slowing (32.5\%); and event re-indexing improves waiting (58.5\% Counting, 42.69\% across all 16 tasks) yet remains weak under slowing (32.9\% Counting, 28.54\% overall) and combined shifts (24.38\% overall).
Because buffer patches retain queues indexed by time, frames, or heuristic contacts, addressing both mechanisms motivates an event-structured state graph whose transition judge receives no timestamps or video clips (\S\ref{sec:method}).

\begin{figure}[t]
  \centering
  \includegraphics[width=0.98\textwidth]{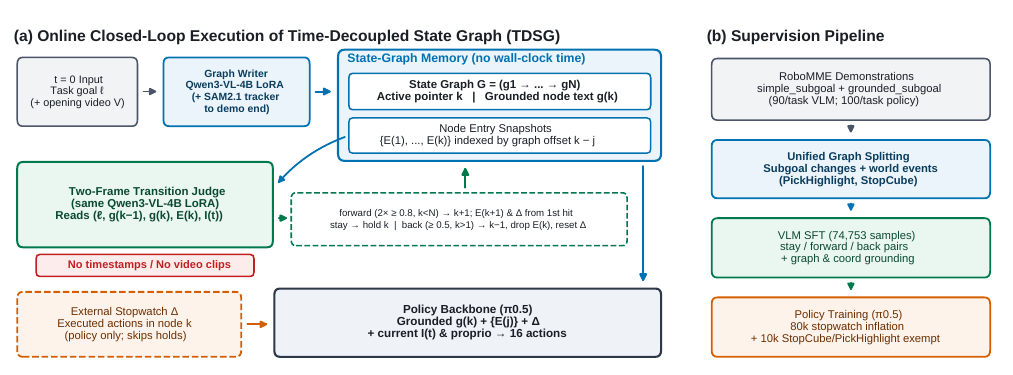}
  \caption{\textbf{Time-Decoupled State Graph (\tdsg{}).} (a)~Online execution maintains an episode-start state graph $G$, active pointer $k$, node-indexed entry snapshots $\{E_j\}$, and an external action-count stopwatch $\Delta$. The judge's two visual inputs are $(E_k, I_t)$ alongside task text and adjacent ungrounded subgoals, with no timestamps or video clips. On forward confirmation ($2\times \ge 0.8$, $k < N$), $E_{k+1}$ and the $\Delta$ origin are retained from the first qualifying query; a backward transition ($k > 1$) resets $\Delta$ at the current query. (b)~Supervision derives from RoboMME subgoals plus one world-event splitting rule.}
  \label{fig:method}
\end{figure}

\section{Time-Decoupled State Graphs}
\label{sec:method}

We introduce \textbf{Time-Decoupled State Graph (TDSG)} on RoboMME's \pizero{} backbone and \texttt{Qwen3-VL-4B} VLM.
Rather than filtering frames before a time-indexed tape, \tdsg{} derives time decoupling from graph structure, maintaining $\mathcal{M}_t = (G, k, \{E_j\}_{j \le k}, \Delta)$ whose nodes define event-equivalence classes and whose transition judge receives no timestamps or video clips (\cref{fig:method}).

\subsection{Architecture, Supervision, and Memory Invariance}
\label{sec:method-arch}

\paragraph{Episode-Start Graph Writer.}
At $t = 0$, the VLM parses instruction $\ell$ into an ordered chain of language nodes $G = (g_1, \dots, g_N)$ with explicit repetition ordinals (e.g., \emph{``place the blue cube onto the target (second time)''}), separating identical scenes at distinct counts.
On the nine opening-video tasks, the writer reads up to 128 uniformly sampled demonstration video frames together with the first execution frame once at $t = 0$.
For ambiguous moving candidates marked with \texttt{@t<y,x>}, off-the-shelf \texttt{SAM2.1 hiera-large} \citep{sam2} propagates the point marker to the last frame of the opening demonstration video (immediately preceding execution frame 0), while \texttt{now<y,x>} markers are used directly; video timestamps never enter online memory or policy inputs.
Opening-video tasks cache 16 uniformly sampled demonstration frames at node 0 for policy visual context, and unstructured trajectory tasks (\texttt{PatternLock}, \texttt{RouteStick}) emit segmented step descriptions.

\paragraph{Two-Frame Visual Transition Judge.}
At $t = 0$ and every 16 executed actions thereafter, the same VLM receives the task instruction $\ell$, adjacent ungrounded node sentences $(g_{k-1}, g_k)$, the current node-entry snapshot $E_k$, and the current front view $I_t$ (two visual inputs, with no timestamps, step counts, or video clips), and outputs $\{\texttt{forward}, \texttt{stay}, \texttt{back}\}$.
Advancement $k \leftarrow k+1$ (for $k < N$) requires two consecutive \texttt{forward} predictions with $p_{\text{forward}} \ge 0.8$.
On confirmation, we retain the image and executed-action count from the first qualifying query as the node entry (so $\Delta$ typically reads 16 at confirmation) and, when a node lacks pre-tracked coordinates, invoke the VLM coordinate grounder over the subgoal prefix up to node $k+1$ and corresponding entry snapshots.
A backward transition ($p_{\text{back}} \ge 0.5$ for $k > 1$) drops $E_k$ and resets $\Delta \leftarrow 0$ at the current query.

\paragraph{Node Snapshots, External Stopwatch, and Training.}
Each visited node $j \le k$ caches one $4 \times 4$-pooled visual snapshot $E_j$ indexed by graph offset $k - j$ inside \pizero{}'s 512-token modulator (replacing 32 time-sampled frames), while grounded sentence $g_k$ feeds the symbolic channel.
Outside the graph, an action-count stopwatch $\Delta$ tracks executed actions since the current node's entry origin (skipping held steps), encoded as $\log(1 + \Delta/20)$ for \pizero{} only and hidden from the judge.
Supervision uses RoboMME subgoals plus one rule splitting exogenous world events that alter the next required action (highlight onset in \texttt{PickHighlight} and target passes in \texttt{StopCube}).
\texttt{Qwen3-VL-4B-Instruct} (LoRA $r=16$) trains 2 epochs on 74,753 VLM samples drawn from 90 demonstrations per task.
\pizero{} trains on node tables from all 1,600 demonstrations for 80k steps with stopwatch inflation ($p=0.5$ on $[\Delta, 239]$), followed by 10k steps exempting the 457/5,820 nodes belonging to \texttt{StopCube} (357 nodes) and the first node of \texttt{PickHighlight} (100 nodes) (\cref{app:method}).

\begin{proposition}[Memory Invariance Under Waits and Stalls]
\label{prop:invariance}
Under waiting and stuttering perturbations, if inference is deterministic (or uses shared randomness) and the initial inputs, query-boundary observations, and executed-action counts match across trajectories, then \tdsg{} produces identical memory updates at every query boundary.
\end{proposition}

The proof appears in \cref{app:proofs}.
Under speed scaling ($s \neq 1$), we do not claim a theoretical error bound because altered closed-loop dynamics can cause a discrete judge threshold to flip and change subsequent transitions.
Empirically on validation, $2\times$ speedup coincides with a higher rate of episodes with a first coordinate or transition error in the VLM predictor (124/320 vs.\ 101/320 at $1\times$, $+7.19$ pp [2.38, 11.99]) and larger closed-loop end-effector tracking error over 83 inspected episodes (median 11.65 vs.\ 6.44\,mm at $1\times$, ratio 1.81; 24.7\% vs.\ 5.2\% of queries exceeding the 95th-percentile demonstration error of 22.35\,mm; \cref{app:method}).

\subsection{Mitigation Results and Standard RoboMME Performance}
\label{sec:mitigation-results}

\begin{table}[t]
  \caption{\textbf{Same-backbone (\pizero{}) mitigation, standard performance, and component ablations} (5,440 rollouts/row on \tempo{}; \pizero{} 16.97\% and \texttt{Oracle} 81.60\% in \cref{tab:tempo-main}). \textbf{(a)}~\tempo{} results and standard 800-episode RoboMME average (\emph{Std-800}; $^*$published \citealp{robomme}, full group breakdown in \cref{tab:app-leaderboard}; the published 800-episode average for \texttt{GroundSG+QwenVL} with step rules is 32.70\%, whereas the no-step-rule variant was evaluated on \tempo{} only; $^\dagger$paired 799-episode gain $+20.65$ [16.42, 24.88] vs.\ reproduced \texttt{FrameSamp+Modul}). \textbf{(b)}~Component ablations, timing-channel controls, and recent four-frame judge ($\Delta T, \Delta D$ = Variant minus \tdsg{} in pp; \texttt{StopCube} over 50 standard ep with lower error $\ell \in [0,1]$ better; \texttt{FrameSamp+Modul} reaches 22/50, $\ell = 0.313$).}
  \label{tab:mitigation}
  \centering
  \scriptsize
  \renewcommand{\arraystretch}{0.95}
  \setlength{\tabcolsep}{3.0pt}
  \resizebox{\textwidth}{!}{%
  \begin{tabular}{@{}lcccccccccc@{}}
    \toprule
    \multicolumn{11}{@{}l}{\textbf{(a) Same-Backbone Mitigation on \tempo{} and Standard RoboMME (800 ep)}} \\
    \midrule
    \textbf{Model (\pizero{} backbone)} & \textbf{Std $S$} & \textbf{Wait} & \textbf{Slow} & \textbf{Fast} & \textbf{Stut} & \textbf{Comb} & \textbf{Tempo $T$} & \textbf{Drop $D$ [95\% CI]} & \textbf{Ret.} & \textbf{Std-800} \\
    \midrule
    \texttt{FrameSamp+Modul} & 44.06 & 30.31 & 28.02 & 40.00 & 34.81 & 20.00 & 31.86 & $+12.21$ [$+9.14$, $+15.37$] & 72.3\% & 46.38 \\
    \quad $\llcorner$ w/o perturbed frames & 44.06 & 43.25 & 44.27 & 41.72 & 41.81 & 45.31 & 42.93 & $+1.13$ [$-0.94$, $+3.24$] & 97.4\% & $-$ \\
    \quad $\llcorner$ w/ event re-indexing \citep{memclock} & 43.44 & 42.69 & 28.54 & 39.38 & 39.38 & 24.38 & 37.44 & $+6.00$ [$+3.26$, $+8.89$] & 86.2\% & $-$ \\
    \texttt{GroundSG+QwenVL} (w/o step rules) & 34.06 & 34.25 & 34.17 & 31.09 & 31.63 & 34.38 & 33.03 & $+1.04$ [$-0.41$, $+2.48$] & 97.0\% & $-$ \\
    \texttt{MemER} & 39.69 & 41.69 & 40.63 & 41.56 & 40.50 & 40.63 & 41.04 & $-1.35$ [$-3.71$, $+1.00$] & 103.4\% & 42.38$^*$ \\
    \textbf{\tdsg{} (Ours)}$^\dagger$ & \textbf{65.94} & \textbf{64.94} & \textbf{64.17} & \textbf{64.22} & \textbf{64.44} & \textbf{62.50} & \textbf{64.39} & \textbf{$+1.54$ [$-0.43$, $+3.54$]} & \textbf{97.7\%} & \textbf{67.13} \\
    \bottomrule
  \end{tabular}}
  \vspace{4pt}

  \setlength{\tabcolsep}{3.4pt}
  \resizebox{\textwidth}{!}{%
  \begin{tabular}{@{}lccccccc@{}}
    \toprule
    \multicolumn{8}{@{}l}{\textbf{(b) \tdsg{} Component Ablations, Timing-Channel Controls, and Recent Four-Frame Judge}} \\
    \midrule
    \textbf{Configuration} & \textbf{Std $S$} & \textbf{Tempo $T$} & \textbf{Drop $D$} & \textbf{$\Delta T$ vs.\ \tdsg{} [95\% CI]} & \textbf{$\Delta D$ vs.\ \tdsg{} [95\% CI]} & \textbf{StopCube (/50)} & \textbf{$\ell$ ($\downarrow$)} \\
    \midrule
    \textbf{\tdsg{} (Full, local stopwatch)} & \textbf{65.94} & \textbf{64.39} & \textbf{$+1.54$} & $-$ & $-$ & 4 & 0.692 \\
    \tdsg{} w/o Subgoal Text & 34.69 & 34.51 & $+0.18$ & $-29.88$ [$-33.83$, $-25.88$] & $-1.37$ [$-4.40$, $+1.52$] & 10 & 0.731 \\
    \tdsg{} (Current-Frame Judge) & 43.44 & 40.90 & $+2.54$ & $-23.50$ [$-26.78$, $-20.25$] & $+1.00$ [$-1.70$, $+3.75$] & 2 & 0.793 \\
    \tdsg{} w/o Node Snapshots & 67.81 & 65.94 & $+1.88$ & $+1.54$ [$-0.59$, $+3.67$] & $+0.33$ [$-2.19$, $+2.85$] & 7 & 0.659 \\
    \tdsg{} (Time-Indexed Snapshots) & 65.63 & 64.67 & $+0.96$ & $+0.27$ [$-1.68$, $+2.25$] & $-0.59$ [$-3.32$, $+2.03$] & 6 & 0.676 \\
    \midrule
    \tdsg{} w/o Stopwatch & 65.63 & 65.27 & $+0.35$ & $+0.88$ [$-0.86$, $+2.70$] & $-1.19$ [$-3.69$, $+1.39$] & 6 & 0.771 \\
    \tdsg{} + Global Action Clock & 63.44 & 64.96 & $-1.52$ & $+0.57$ [$-1.43$, $+2.56$] & $-3.07$ [$-6.02$, $-0.16$] & 4 & 0.791 \\
    \tdsg{} (Recent four-frame judge) & 52.81 & 44.69 & $+8.13$ & $-19.71$ [$-22.13$, $-17.32$] & $+6.58$ [$+3.55$, $+9.65$] & $-$ & $-$ \\
    \bottomrule
  \end{tabular}}
\end{table}

\paragraph{RoboMME-Tempo Mitigation.}
\Cref{tab:mitigation}a compares \tdsg{} against same-backbone baselines (per-task results in \cref{tab:app-pertask}).
\tdsg{} reaches 65.94\% standard (211/320) and 64.39\% Tempo mean ($T/S = 97.7\%$, 7.5\% flip rate), with drop $D = +1.54$ pp [$-0.43$, $+3.54$].
All five family-wise drop intervals include zero (Wait 1.00 [$-1.06$, 3.06], Stutter 1.50 [$-0.63$, 3.63], Slow 1.77 [$-1.35$, 4.79], Fast 1.72 [$-1.25$, 4.84], Combined 3.44 [$-0.31$, 7.19]), though the upper bounds do not rule out modest residual loss (especially $+7.19$ pp on Combined).
Against same-backbone baselines, \tdsg{} improves Tempo by $+32.54$ pp [28.52, 36.54] over \texttt{FrameSamp+Modul} (reducing drop by $-10.66$ pp [$-14.39$, $-7.13$]), $+21.46$ pp over perturbed-frame exclusion, $+31.37$ pp over \texttt{GroundSG+QwenVL} without step rules, and $+23.36$ pp over \texttt{MemER}.
Across backbones, 5.71B \texttt{SimpleMemVLA} retains a higher overall Tempo average (70.29\% vs.\ 64.39\%), whereas \tdsg{} achieves higher success on the three severe conditions of 120\,s wait (64.06\% vs.\ 27.19\%, $+36.88$ pp), $0.25\times$ slow (63.44\% vs.\ 34.38\%, $+29.06$ pp), and combined shift (62.50\% vs.\ 47.81\%, $+14.69$ pp).
Leave-one-task-out checks confirm that $D(\texttt{FS}) - D(\tdsg)$ remains positive across all 16 exclusions (8.75--11.90 pp; \cref{app:sensitivity}), and on the 110 episodes solved by both models under standard tempo, \tdsg{} retains 93.92\% vs.\ 67.33\% for \texttt{FrameSamp+Modul}.
These evaluations use one training seed (CIs reflect episode sampling), subgoal supervision, 90k policy steps (vs.\ 80k), and higher inference compute for the full model on the standard 320 episodes (29.17 VLM calls/ep, 5.47\,s/ep VLM time, 319.56 TFLOPs/ep = $4.73\times$ \pizero{} excluding SAM2.1; \cref{app:cost}).

\paragraph{Standard RoboMME Evaluation (800 ep).}
\label{sec:std-transfer}
On the full 800-episode standard RoboMME test set (which contains the 320 base episodes as a subset; \cref{tab:mitigation}a and \cref{tab:app-leaderboard}), \tdsg{} solves 537/800 episodes (67.13\%) vs.\ 371/800 (46.38\%, published 44.51\%) for reproduced \texttt{FrameSamp+Modul} ($+20.75$ pp raw).
One \texttt{VideoPlaceOrder} episode had different reset sequence lengths (916 vs.\ 925 demonstration frames before execution); we retain both outcomes in the raw 800-episode rates and report a paired analysis on the other 799 matched episodes ($+20.65$ pp [16.42, 24.88], $1.96 \times \text{SE}$; sensitivity range $[+20.50, +20.75]$ pp across $\{-1, 0, +1\}$).
Gains concentrate in \emph{Permanence} (78.0\% vs.\ 27.0\%) and \emph{Reference} (80.5\% vs.\ 36.5\%), while \emph{Counting} (66.0\% vs.\ 69.0\%) and \emph{Imitation} (44.0\% vs.\ 53.0\%) trail due to \texttt{StopCube}, \texttt{PatternLock}, and \texttt{RouteStick}.

\subsection{Component Ablations and Timing Channels}
\label{sec:ablations}

We evaluate 11 ablation configurations across 59,840 \tempo{} rollouts (\cref{tab:mitigation}b; five additional controls sharing the four-frame judge row appear in \cref{tab:app-design}, totaling 65,940 rollouts across all 12 full-model and ablation configurations when including the additional standard episodes), separating \emph{accuracy} from \emph{drop reduction}.

\paragraph{Node text, entry snapshots, and four-frame judge.}
Removing active node sentences drops Tempo by $-29.88$ pp (to 34.51\%), and judging from the current frame alone drops it by $-23.50$ pp (to 40.90\%).
Additional controls (\cref{tab:app-design}) show that dropping coordinates ($-24.00$ pp), opening video ($-19.06$ pp), and SAM2.1 tracking ($-4.80$ pp Tempo, $-10.56$ pp on the 9 opening-video tasks) also reduce accuracy.
Replacing our two-frame judge with a recent four-frame judge inspired by \texttt{HiMe} (sampling 4 frames at 16-environment-frame stride while querying every 16 executed actions) lowers standard accuracy by $-13.13$ pp, lowers Tempo by $-19.71$ pp, and adds $+6.58$ pp [3.55, 9.65] of drop (with row-level drops of 12.56 on Wait, 11.04 on Slow, and 16.88 on Combined).
Because this variant simultaneously changes reference timing, frame count, and VLM training from a lower standard baseline, we treat it as joint evidence rather than single-factor isolation.

\paragraph{Policy snapshots, timing channels, and \texttt{StopCube}.}
Zeroing policy-side snapshots while retaining entry snapshots in the judge (\emph{w/o Node Snapshots}, 65.94\%, $\Delta T = +1.54$) or time-indexing them (64.67\%, $\Delta T = +0.27$) does not degrade accuracy or drop, and $\Delta D$ spans zero across all four structural ablations above the divider in \cref{tab:mitigation}b (whereas removing the object tracker in \cref{tab:app-design} yields $\Delta D = -1.13$ [$-1.86$, $-0.47$]).
Across the three matched 90k-step clock variants in \cref{tab:mitigation}b (local stopwatch, \emph{w/o Stopwatch}, and \emph{Global Action Clock} using cumulative executed action progress), mean perturbed success ranges from 64.39\% to 65.27\% ($\Delta T = +0.88$ [$-0.86$, $+2.70$] without stopwatch; $+0.57$ [$-1.43$, $+2.56$] with global clock), and \emph{Global Action Clock} yields $\Delta D = -3.07$ pp [$-6.02$, $-0.16$] (decomposing algebraically into $\Delta S = -2.50$ minus $\Delta T = +0.57$).
Overall, the core accuracy and robustness gains come from grounded node text and two-frame entry-snapshot judging, whereas policy-side snapshot choices and clock variants remain within statistical noise; clamping the trained \tdsg{} stopwatch to zero on validation still lowers the 15 non-\texttt{StopCube} tasks by $-2.13$ pp [$-4.19$, $-0.08$], showing that the trained policy uses this input slot.
On all 50 standard \texttt{StopCube} episodes (\cref{tab:mitigation}b, \cref{tab:app-stopcube}), \tdsg{}, \emph{Global Action Clock}, \emph{w/o Stopwatch}, and \texttt{FrameSamp+Modul} solve 4, 4, 6, and 22 episodes ($\ell = 0.692, 0.791, 0.771, 0.313$).
Relative to no clock, the local stopwatch reduces missed presses (20 vs.\ 29, uncorrected McNemar $p = 0.049$) while increasing early presses (21 vs.\ 13), and an offline remaining-step probe over 100 demos (\cref{app:method}) lowers MAE only from 18.51 to 15.60 steps when given a prior query image, indicating that continuous phase timing remains challenging for purely discrete state graphs.

\section{Limitations and Conclusion}
\label{sec:conclusion}

\paragraph{Limitations.}
We evaluated one training seed across simulated tabletop tasks, and physical-robot evaluation is left for future work.
\tdsg{} relies on subgoal supervision, 90k training steps, and extra inference compute for the full system (29.17 VLM calls/ep and $4.73\times$ \pizero{} FLOPs excluding SAM2.1 on the standard 320 episodes).
Under $2\times$ speedup, altered closed-loop tracking coincides with higher judge error rates, and discrete state progress alone is insufficient for continuous external timing tasks such as \texttt{StopCube} (4/50).

\paragraph{Conclusion.}
We introduced \tempo{} (16 RoboMME tasks $\times$ 17 timing conditions) and evaluated eight manipulation systems, showing that leading time-indexed policies drop 12.21 and 17.52 pp under tempo shifts while filtering or retiming memory inputs recovers 11.07 and 17.23 pp.
Controlled probes separate clock-reading shortcuts from slow-side evidence eviction and show that buffer patches trade off across axes.
On \pizero{}, \tdsg{} reaches 64.39\% Tempo success ($T/S = 97.7\%$), outperforms same-backbone baselines by 21.46--32.54 pp, surpasses 5.71B \texttt{SimpleMemVLA} on the 120\,s wait, $0.25\times$ slow, and combined shifts, and lifts standard 800-episode RoboMME success from 46.38\% to 67.13\%.
Ablations confirm grounded node sentences and entry-snapshot judging as primary drivers, leaving continuous timing and lower-overhead event memory for future work.

\bibliographystyle{plainnat}
\bibliography{refs}

\newpage
\appendix

\section{Proofs of Propositions~\ref{prop:shortcut} and~\ref{prop:invariance}}
\label{app:proofs}

\begin{proof}[Proof of Proposition~\ref{prop:shortcut}]
Let $\mathcal{D}_{\text{demo}}$ be a distribution over demonstrations executing at a fixed tempo such that along every trajectory $(o_0, a_0, \dots, o_T) \sim \mathcal{D}_{\text{demo}}$, the latent discrete task progress $z_t$ satisfies $z_t = f(t)$ almost surely.
Consider any optimal event-conditioned policy $\pi^*(a \mid o_t, z_t)$ minimizing the expected behavior-cloning objective
\[
  \mathcal{L}(\pi) = \mathbb{E}_{(o, a, z) \sim \mathcal{D}_{\text{demo}}} \!\left[ \sum_{t=0}^{T} \ell_{\text{BC}}\!\left(\pi(\cdot \mid o_t, m_t),\, a_t\right) \right].
\]
Define the clock-reading policy $\tilde{\pi}(a \mid o_t, t) = \pi^*(a \mid o_t, f(t))$.
Because $z_t = f(t)$ almost surely under $\mathcal{D}_{\text{demo}}$, we have $\tilde{\pi}(\cdot \mid o_t, t) = \pi^*(\cdot \mid o_t, z_t)$ at every step $t$ of every training demonstration, and hence $\mathcal{L}(\tilde{\pi}) = \mathcal{L}(\pi^*)$.
Imitation loss on fixed-tempo demonstrations therefore cannot distinguish $\tilde{\pi}$ from $\pi^*$.

Now consider a counting task executed at near-constant demonstration rate where completion requires $N$ repetitions completed around demonstration time $T_N$ (so $f(t)$ reaches the stopping state at $t = T_N$) and stopping depends on inferred progress.
Under uniform speed scaling $s > 0$, executed progress at wall-clock step $t$ is $u(t) = s \cdot t$ and true progress is $z_t = f(s \cdot t)$.
For slowing ($s < 1$), $\tilde{\pi}$ reads $f(T_N)$ at wall time $T_N$ when true executed progress is only $u(T_N) = s T_N$, predicting under-execution (approximately $s N < N$ repetitions).
Conversely, for speedup ($s > 1$), at true completion time $t = T_N / s < T_N$, $\tilde{\pi}$ still infers incomplete progress $f(T_N / s) < f(T_N)$, predicting excess repetitions until either $t = T_N$ or the environment terminates on the first extra repetition.
\end{proof}

\begin{proof}[Proof of Proposition~\ref{prop:invariance}]
Let $h_t$ be a standard trajectory and $h'_{t'}$ a trajectory under a waiting or stuttering perturbation $\tau$ such that initial inputs match ($\ell = \ell'$, opening video $V = V'$, and initial observation $o_0 = o'_0$) and, at every query boundary $q = 0, 1, \dots$ indexed by executed action count $u_q = 16 q$, the observations and proprioception entering the memory system match ($o_{t_q} = o'_{t'_q}$).
Let the full memory update state at query $q$ be
\[
  \Sigma_q = (G, k_q, \{E_j\}_{j \le k_q}, \Delta_q, p_q, \tilde{E}_q, \tilde{u}_q),
\]
where $p_q \in \{0, 1\}$ is the pending-confirmation flag, $\tilde{E}_q$ is the candidate entry snapshot cached on a first qualifying \texttt{forward} prediction, and $\tilde{u}_q$ is the executed action count at that first qualifying query.

We proceed by induction on $q$.
At $q = 0$ ($t_0 = t'_0 = 0$, $u_0 = 0$), both trajectories invoke the graph writer and initial judge pass on identical $(\ell, V, o_0)$ under deterministic inference (or shared randomness), yielding identical $G = G'$, $k_0 = k'_0$, $E_1 = E'_1$, $\Delta_0 = \Delta'_0 = 0$, and pending state $(p_0, \tilde{E}_0, \tilde{u}_0) = (p'_0, \tilde{E}'_0, \tilde{u}'_0)$.

Assume $\Sigma_q = \Sigma'_q$ after query $q$.
Between queries $q$ and $q+1$, waiting and stuttering insert held steps during which the executed action counter $u$ does not advance and neither the transition judge, the pending state, nor the stopwatch $\Delta$ is updated.
At query $q+1$ ($u_{q+1} = 16(q+1)$), both trajectories have advanced by exactly 16 executed actions since query $q$ and present identical observations $I_{t_{q+1}} = I'_{t'_{q+1}}$ alongside identical $(\ell, g_{k_q-1}, g_{k_q}, E_{k_q})$.
Under deterministic inference (or shared randomness), the judge emits identical probabilities and transition actions:
(i)~on a first qualifying \texttt{forward} ($p_q = 0$, $p_{\text{forward}} \ge 0.8$, $k_q < N$), both trajectories hold $k_{q+1} = k_q$, increment $\Delta_{q+1} = \Delta_q + 16$, and enter the pending state with $p_{q+1} = 1$, $\tilde{E}_{q+1} = I_{t_{q+1}}$, and $\tilde{u}_{q+1} = u_{q+1}$;
(ii)~on a second consecutive qualifying \texttt{forward} ($p_q = 1$, $p_{\text{forward}} \ge 0.8$, $k_q < N$), both advance $k_{q+1} = k_q + 1$, commit $E_{k_{q+1}} = \tilde{E}_q$, set $\Delta_{q+1} = u_{q+1} - \tilde{u}_q$, invoke identical coordinate grounding if needed, and clear $p_{q+1} = 0$;
(iii)~on \texttt{back} ($p_{\text{back}} \ge 0.5$, $k_q > 1$), both decrement $k_{q+1} = k_q - 1$, drop $E_{k_q}$, reset $\Delta_{q+1} = 0$ at query $q+1$, and clear $p_{q+1} = 0$;
(iv)~otherwise, both hold $k_{q+1} = k_q$, increment $\Delta_{q+1} = \Delta_q + 16$, and clear $p_{q+1} = 0$.
Hence $\Sigma_{q+1} = \Sigma'_{q+1}$ for all $q$, establishing identical memory updates at every query boundary.
\end{proof}

\section{Demonstration Tempo Predictability}
\label{app:premise}

To test the fixed-tempo premise of Proposition~\ref{prop:shortcut} directly on RoboMME's 1,600 training demonstrations (100/task), we predict the repetition-aware current subgoal (where distinct repetitions such as 2nd vs.\ 3rd pick count as separate classes) using \emph{only} elapsed execution step within each task and difficulty level (taking the mode across training folds), and compare against a time-blind majority-subgoal baseline via five-fold demonstration splits (\cref{tab:app-premise}).
Elapsed step alone achieves \textbf{56.4\%} average accuracy across all 16 tasks versus \textbf{34.3\%} without time ($+22.1$ pp).
As noted in \S\ref{sec:diag-premise}, across the 16 tasks this per-task predictability correlates weakly and negatively with \texttt{FrameSamp+Modul}'s absolute drop (Pearson $r = -0.248$, Spearman $\rho = -0.202$).
High-predictability video reference tasks (\texttt{VideoPlaceOrder} 96.8\%) have lower baseline accuracy or depend heavily on video content, whereas moderate-predictability counting tasks (\texttt{PickXtimes} 28.4\%, \texttt{SwingXtimes} 46.9\%) achieve 90\% standard accuracy and suffer the largest absolute drops (41.3 and 35.3 pp).
Accordingly, we use \cref{tab:app-premise} solely to verify the availability of temporal cues in demonstrations rather than as a cross-task drop predictor.

\begin{table}[ht]
  \caption{\textbf{Subgoal predictability from elapsed time alone} (\%, five-fold held-out accuracy across 1,600 RoboMME training demonstrations, weighted by demonstration count times mean step length within task difficulties and averaged equally across tasks). Time-Only predicts the modal repetition-aware subgoal at each step; Majority predicts the modal subgoal without time.}
  \label{tab:app-premise}
  \centering
  \scriptsize
  \resizebox{\textwidth}{!}{%
  \begin{tabular}{@{}llcc|llcc@{}}
    \toprule
    \textbf{Task} & \textbf{Suite} & \textbf{Time-Only} & \textbf{Majority} & \textbf{Task} & \textbf{Suite} & \textbf{Time-Only} & \textbf{Majority} \\
    \midrule
    \texttt{BinFill} & Counting & 43.3 & 34.3 & \texttt{PickHighlight} & Reference & 60.6 & 35.3 \\
    \texttt{StopCube} & Counting & 90.2 & 69.8 & \texttt{VideoRepick} & Reference & 75.0 & 29.2 \\
    \texttt{PickXtimes} & Counting & 28.4 & 11.1 & \texttt{VideoPlaceButton} & Reference & 96.6 & 62.8 \\
    \texttt{SwingXtimes} & Counting & 46.9 & 16.0 & \texttt{VideoPlaceOrder} & Reference & 96.8 & 62.0 \\
    \midrule
    \texttt{ButtonUnmask} & Permanence & 61.8 & 45.2 & \texttt{MoveCube} & Imitation & 47.4 & 23.9 \\
    \texttt{VideoUnmask} & Permanence & 44.8 & 30.4 & \texttt{InsertPeg} & Imitation & 52.4 & 28.0 \\
    \texttt{VideoUnmaskSwap} & Permanence & 42.9 & 33.7 & \texttt{PatternLock} & Imitation & 17.3 & 14.9 \\
    \texttt{ButtonUnmaskSwap} & Permanence & 75.3 & 29.1 & \texttt{RouteStick} & Imitation & 23.3 & 23.8 \\
    \midrule
    \multicolumn{4}{l|}{\textbf{Suite Means} Counting 52.2 vs.\ 32.8 \;\textbar\; Permanence 56.2 vs.\ 34.6} &
    \multicolumn{4}{l}{\textbf{Reference} 82.3 vs.\ 47.3 \;\textbar\; \textbf{Imitation} 35.1 vs.\ 22.6 \;\textbar\; \textbf{All 16} 56.4 vs.\ 34.3} \\
    \bottomrule
  \end{tabular}}
\end{table}

\section{Benchmark Implementation and Verification}
\label{app:benchmark}

\paragraph{Schedules and Seeds.}
Pauses and stalls are anchored to \emph{executed steps} (non-held control steps advancing policy commands).
Each waiting level splits its planned total (1, 3, 10, 30, 120\,s, corresponding to 20, 60, 200, 600, and 2,400 steps at 20\,Hz) into two equal holds on the 177/320 episodes that have at least two interior subgoals, starting 0--20 executed steps after two sampled non-final subgoals with a minimum 20-step spacing (which may shift the second trigger).
Episodes with one interior subgoal (107/320) execute a single hold for the full duration after that subgoal, and episodes with none (36/320) execute a single hold anchored 20--40 executed steps after execution starts.
Stalls are sampled independently within each subgoal segment with exponential inter-arrival gaps (mean 40 executed steps = 2\,s) and exponential durations scaled to the level mean (2, 4, 10, 20, 40 steps; minimum 1 step), dropping any stall past segment end.
Random schedules are seeded by hashing \texttt{(task, episode, family)} so every model and severity level shares identical planned anchor points and stall locations (though closed-loop policies can terminate early or reach different progress).
All 320 test episodes and 16 perturbed schedules are fixed and checked at runtime.

\paragraph{Scripted-Motion Synchronization.}
Every timed element in RoboMME (sliding or appearing cubes, container hide/swap animations, highlights, static-hold checks) reads the environment step counter.
Before each control step, the \tempo{} wrapper sets this counter to $\lfloor u(t) \rfloor$.
Because RoboMME animations expect one invocation per integer step, when $s > 1$ skips integers the wrapper invokes intermediate animation callbacks sequentially without stepping physics between them, and during holds restores poses without re-invoking callbacks.
Without this synchronization, speedup skips container put-down steps and slowing repeats swap endpoints, breaking demonstration replay.

\paragraph{Protocol Checker and Determinism.}
An independent checker re-implements the perturbation equations and checks all 704 demonstration replays (32 demos $\times$ 22 conditions: the 17 benchmark conditions plus five additional probe settings of zero-intensity, $1.5\times$, $2.5\times$, $3\times$, and $4\times$), verifying command match, interpolation under $s$, held targets during pauses and stalls, query timing every 16 executed actions, synchronized task clock, and zero-intensity identity.
All 544 benchmark replays (32 demos $\times$ 17 conditions) succeeded, 688/704 replays succeeded across all 22 settings (with $2.5\times$, $3\times$, and $4\times$ dropping to 31/32, 28/32, and 21/32), and the protocol checker passed all 704/704 runs with zero invariant violations.
For JAX inference on GPU, enabling XLA deterministic mode eliminates cross-run autotuning variance, making wrapped zero-intensity rollouts bit-identical to unwrapped execution on checked episodes.

\paragraph{Implementation Details and Upstream Licenses.}
All evaluations use GPU Vulkan rendering matching RoboMME (CPU lavapipe alters shading of untextured objects and is excluded from all tables).
We note three minor implementation adjustments.
First, \texttt{TTT+Expert}'s released server allocates 4,096-frame positional tables and crashes on long episodes (waiting levels, $0.25\times$, combined); we use RoboMME's on-the-fly position calculation from its perceptual buffers so positions $\le 4,096$ match the original table. On standard 800 episodes our reproduction gives 19.50\% vs.\ published 22.35\% (with the main gap on \texttt{PickXtimes}, 30\% vs.\ 63.8\%, while \texttt{TokenDrop+Modul} reproduces \texttt{PickXtimes} at 82\% vs.\ 83.6\%).
Second, \texttt{MemER}'s subgoal predictor samples 8 frames at stride 2 and raises an index error when 2--14 frames exist (occurring at the second query under $1.33\times$ and $2\times$); we return the available strided frames up to 8.
Third, \texttt{SimpleMemVLA}'s released server seeds RNG once at startup, inducing request-order stochasticity (5/88 flips on untriggered waiting episodes and 133/1,360 flips on repeated counting runs).
The event re-indexing baseline \citep{memclock} uses the authors' released contact detector (gripper width plus grasp force).
Regarding upstream attribution, the RoboMME codebase and SAM2.1 are distributed under Apache-2.0, and evaluated third-party checkpoints follow their respective upstream licenses.

\section{Complete Benchmark and Mechanistic Diagnostic Tables}
\label{app:full}

\Cref{tab:app-ws,tab:app-speed} provide per-level success rates behind \cref{fig:curves} (including both \texttt{GroundSG+QwenVL} variants), \cref{tab:app-suites-stats} gives the four-suite breakdown and flip rates for \cref{tab:tempo-main}, \cref{tab:app-pertask} lists per-task \tdsg{} vs.\ \texttt{FrameSamp+Modul} results, \cref{tab:app-recount} summarizes counting error types across perturbation families, and \cref{tab:app-probes-ab,tab:app-probes-ce} compile all numerical entries behind \cref{fig:analysis}(a)--(e).

\begin{table}[ht]
  \caption{\textbf{Per-level success rates (\%) for Waiting (1--120\,s) and Stuttering (0.1--2.0\,s)} on \tempo{} (320 episodes/cell).}
  \label{tab:app-ws}
  \centering
  \scriptsize
  \setlength{\tabcolsep}{4pt}
  \begin{tabular}{@{}lcccccccccc@{}}
    \toprule
    & \multicolumn{5}{c}{\textbf{Waiting (planned total)}} & \multicolumn{5}{c}{\textbf{Stuttering (mean stall / 2\,s)}} \\
    \cmidrule(lr){2-6}\cmidrule(lr){7-11}
    \textbf{Model} & \textbf{1\,s} & \textbf{3\,s} & \textbf{10\,s} & \textbf{30\,s} & \textbf{120\,s} & \textbf{0.1\,s} & \textbf{0.2\,s} & \textbf{0.5\,s} & \textbf{1\,s} & \textbf{2\,s} \\
    \midrule
    \pizero{} (no memory) & 16.25 & 16.56 & 18.44 & 17.81 & 18.13 & 15.94 & 15.31 & 17.50 & 16.88 & 16.25 \\
    \texttt{FrameSamp+Modul} & 40.94 & 35.00 & 26.88 & 26.88 & 21.88 & 44.38 & 40.00 & 37.19 & 28.75 & 23.75 \\
    \texttt{TokenDrop+Modul} & 35.31 & 34.69 & 36.88 & 35.31 & 37.19 & 38.44 & 32.50 & 32.81 & 32.81 & 28.75 \\
    \texttt{TTT+Expert} & 19.38 & 17.81 & 17.81 & 17.81 & 18.44 & 17.50 & 18.44 & 19.38 & 17.50 & 17.50 \\
    \texttt{GroundSG+QwenVL} & 35.94 & 37.50 & 36.56 & 35.63 & 36.88 & 35.31 & 34.69 & 33.13 & 32.19 & 31.25 \\
    \quad $\llcorner$ w/o step rules & 33.44 & 34.69 & 34.06 & 33.75 & 35.31 & 32.81 & 32.50 & 31.88 & 31.25 & 29.69 \\
    \texttt{MemER} & 40.94 & 43.13 & 42.19 & 40.31 & 41.88 & 40.31 & 40.00 & 39.69 & 40.31 & 42.19 \\
    \texttt{SimpleMemVLA} & 85.94 & 78.75 & 76.56 & 61.88 & 27.19 & 86.88 & 84.06 & 80.63 & 76.56 & 73.44 \\
    \textbf{\tdsg{} (Ours)} & \textbf{65.94} & \textbf{64.69} & \textbf{65.00} & \textbf{65.00} & \textbf{64.06} & \textbf{64.38} & \textbf{65.94} & \textbf{65.31} & \textbf{63.44} & \textbf{63.13} \\
    \texttt{GroundSG+Oracle} & 81.88 & 80.94 & 81.56 & 82.19 & 82.19 & 83.44 & 81.88 & 82.19 & 81.88 & 83.13 \\
    \bottomrule
  \end{tabular}
\end{table}

\begin{table}[ht]
  \caption{\textbf{Per-level success rates (\%) for Speed Scaling ($0.25\times$--$2\times$)} on \tempo{} (320 episodes/cell).}
  \label{tab:app-speed}
  \centering
  \scriptsize
  \setlength{\tabcolsep}{6pt}
  \begin{tabular}{@{}lcccccc@{}}
    \toprule
    \textbf{Model} & \textbf{$0.25\times$} & \textbf{$0.5\times$} & \textbf{$0.75\times$} & \textbf{$1\times$ (Std)} & \textbf{$1.33\times$} & \textbf{$2\times$} \\
    \midrule
    \pizero{} (no memory) & 18.75 & 17.50 & 17.19 & 15.94 & 15.94 & 15.31 \\
    \texttt{FrameSamp+Modul} & 16.88 & 26.56 & 40.63 & 44.06 & 45.31 & 34.69 \\
    \texttt{TokenDrop+Modul} & 26.56 & 27.50 & 31.25 & 35.63 & 36.56 & 31.56 \\
    \texttt{TTT+Expert} & 13.44 & 16.25 & 15.94 & 18.13 & 19.06 & 20.31 \\
    \texttt{GroundSG+QwenVL} & 35.00 & 33.75 & 35.94 & 36.88 & 34.38 & 32.50 \\
    \quad $\llcorner$ w/o step rules & 34.38 & 34.06 & 34.06 & 34.06 & 31.88 & 30.31 \\
    \texttt{MemER} & 39.38 & 39.38 & 43.13 & 39.69 & 40.31 & 42.81 \\
    \texttt{SimpleMemVLA} & 34.38 & 67.81 & 80.63 & 87.81 & 84.69 & 77.50 \\
    \textbf{\tdsg{} (Ours)} & \textbf{63.44} & \textbf{65.00} & \textbf{64.06} & \textbf{65.94} & \textbf{64.69} & \textbf{63.75} \\
    \texttt{GroundSG+Oracle} & 81.56 & 80.63 & 83.13 & 81.56 & 79.06 & 79.69 \\
    \bottomrule
  \end{tabular}
\end{table}

\begin{table}[ht]
  \caption{\textbf{Suite breakdown (Std / Tempo \%) and flip rates (\%)} across \tempo{} baselines and \tdsg{}. Flip rate measures the average fraction of standard-solved episodes (count in parentheses) that fail across the 16 perturbed conditions.}
  \label{tab:app-suites-stats}
  \centering
  \scriptsize
  \setlength{\tabcolsep}{4pt}
  \begin{tabular}{@{}lccccc@{}}
    \toprule
    \textbf{Model} & \textbf{Count (S / T)} & \textbf{Perm (S / T)} & \textbf{Ref (S / T)} & \textbf{Imit (S / T)} & \textbf{Flip Rate (\%)} \\
    \midrule
    \pizero{} (no memory) & 22.50 / 23.75 & 18.75 / 20.70 & 12.50 / 13.36 & 10.00 / 10.08 & 15.8 (51) \\
    \texttt{FrameSamp+Modul} & 63.75 / 37.34 & 26.25 / 23.98 & 37.50 / 30.16 & 48.75 / 35.94 & 37.3 (141) \\
    \quad $\llcorner$ w/o perturbed frames & $-$ & $-$ & $-$ & $-$ & 11.3 (141) \\
    \texttt{TokenDrop+Modul} & 53.75 / 42.73 & 23.75 / 22.42 & 33.75 / 34.14 & 31.25 / 31.48 & 24.8 (114) \\
    \texttt{TTT+Expert} & 18.75 / 21.72 & 21.25 / 18.36 & 22.50 / 20.16 & 10.00 / 10.47 & 30.5 (58) \\
    \texttt{GroundSG+QwenVL} & 43.75 / 39.77 & 42.50 / 39.69 & 38.75 / 36.56 & 22.50 / 22.58 & 12.1 (118) \\
    \quad $\llcorner$ w/o step rules & $-$ & $-$ & $-$ & $-$ & 9.1 (109) \\
    \texttt{MemER} & 43.75 / 44.38 & 53.75 / 55.55 & 36.25 / 38.05 & 25.00 / 26.17 & 12.0 (127) \\
    \texttt{SimpleMemVLA} & 92.50 / 64.14 & 97.50 / 80.70 & 81.25 / 69.77 & 80.00 / 66.56 & 22.1 (281) \\
    \quad $\llcorner$ w/o perturbed frames & $-$ & $-$ & $-$ & $-$ & 2.9 (281) \\
    \textbf{\tdsg{} (Ours)} & \textbf{63.75 / 64.30} & \textbf{80.00 / 75.23} & \textbf{80.00 / 81.09} & \textbf{40.00 / 36.95} & \textbf{7.5 (211)} \\
    \texttt{GroundSG+Oracle} & 85.00 / 82.27 & 87.50 / 90.47 & 88.75 / 88.13 & 65.00 / 65.55 & 3.7 (261) \\
    \bottomrule
  \end{tabular}
\end{table}

\begin{table}[ht]
  \caption{\textbf{Per-task success rates (\%)} for \texttt{FrameSamp+Modul} (FS) vs.\ \tdsg{} on \tempo{} (Std $S$ over 20 ep/task, Tempo $T$ over 320 ep-conds/task). $\Delta T = T(\tdsg) - T(\text{FS})$ in pp.}
  \label{tab:app-pertask}
  \centering
  \scriptsize
  \setlength{\tabcolsep}{3.6pt}
  \begin{tabular}{@{}lccccc|lccccc@{}}
    \toprule
    \textbf{Task} & \textbf{FS $S$} & \textbf{FS $T$} & \textbf{\tdsg{} $S$} & \textbf{\tdsg{} $T$} & \textbf{$\Delta T$} & \textbf{Task} & \textbf{FS $S$} & \textbf{FS $T$} & \textbf{\tdsg{} $S$} & \textbf{\tdsg{} $T$} & \textbf{$\Delta T$} \\
    \midrule
    \texttt{BinFill} & 40.00 & 36.88 & 60.00 & 65.63 & $+28.75$ & \texttt{PickHighlight} & 20.00 & 19.69 & 70.00 & 73.13 & $+53.44$ \\
    \texttt{StopCube} & 35.00 & 9.06 & 5.00 & 8.13 & $-0.94$ & \texttt{VideoRepick} & 35.00 & 22.81 & 85.00 & 86.25 & $+63.44$ \\
    \texttt{PickXtimes} & 90.00 & 48.75 & 100.00 & 98.13 & $+49.38$ & \texttt{VideoPlaceButton} & 45.00 & 39.06 & 85.00 & 85.00 & $+45.94$ \\
    \texttt{SwingXtimes} & 90.00 & 54.69 & 90.00 & 85.31 & $+30.63$ & \texttt{VideoPlaceOrder} & 50.00 & 39.06 & 80.00 & 80.00 & $+40.94$ \\
    \texttt{ButtonUnmask} & 20.00 & 14.38 & 90.00 & 88.13 & $+73.75$ & \texttt{MoveCube} & 75.00 & 63.44 & 85.00 & 83.75 & $+20.31$ \\
    \texttt{VideoUnmask} & 35.00 & 33.75 & 100.00 & 100.00 & $+66.25$ & \texttt{InsertPeg} & 10.00 & 6.56 & 15.00 & 14.06 & $+7.50$ \\
    \texttt{VideoUnmaskSwap} & 30.00 & 28.13 & 95.00 & 85.31 & $+57.19$ & \texttt{PatternLock} & 50.00 & 34.69 & 25.00 & 19.69 & $-15.00$ \\
    \texttt{ButtonUnmaskSwap} & 20.00 & 19.69 & 35.00 & 27.50 & $+7.81$ & \texttt{RouteStick} & 60.00 & 39.06 & 35.00 & 30.31 & $-8.75$ \\
    \bottomrule
  \end{tabular}
\end{table}

\begin{table}[ht]
  \caption{\textbf{Counting-suite error recount} across the 4 counting tasks (exact count / under-count / over-count episodes; denominators are Std 80, Wait 400, Slow 240, Fast 160, Combo 80, and remaining episodes are wrong-pick or unfinished non-count failures; \emph{exact} counts correct repetitions even when \texttt{StopCube} press timing misses).}
  \label{tab:app-recount}
  \centering
  \scriptsize
  \setlength{\tabcolsep}{4.5pt}
  \begin{tabular}{@{}lccccc@{}}
    \toprule
    \textbf{Model} & \textbf{Std (/80)} & \textbf{Wait (/400)} & \textbf{Slow (/240)} & \textbf{Fast (/160)} & \textbf{Combo (/80)} \\
    \midrule
    \pizero{} (no memory) & 18 / 35 / 6 & 98 / 164 / 33 & 59 / 107 / 13 & 36 / 67 / 13 & 18 / 34 / 6 \\
    \texttt{FrameSamp+Modul} & 52 / 13 / 3 & 143 / 143 / 22 & 75 / 108 / 1 & 82 / 22 / 18 & 21 / 42 / 2 \\
    \quad $\llcorner$ w/o perturbed frames & 52 / 13 / 3 & 259 / 70 / 24 & 166 / 37 / 9 & 98 / 26 / 5 & 57 / 12 / 3 \\
    \texttt{SimpleMemVLA} & 74 / 6 / 0 & 251 / 34 / 58 & 115 / 50 / 9 & 108 / 8 / 4 & 29 / 19 / 8 \\
    \quad $\llcorner$ w/o perturbed frames & 74 / 6 / 0 & 366 / 32 / 0 & 225 / 13 / 0 & 138 / 13 / 1 & 77 / 2 / 0 \\
    \texttt{GroundSG+Oracle} & 70 / 0 / 0 & 332 / 1 / 0 & 207 / 1 / 0 & 127 / 2 / 0 & 64 / 1 / 0 \\
    \bottomrule
  \end{tabular}
\end{table}

\begin{table}[ht]
  \caption{\textbf{Mechanistic probe results for Figure~\ref{fig:analysis}(a)--(b).} \textbf{(a)}~Past-equivalence button-press rates (\%) over 100 demonstration-derived groups; \emph{Mem($\cdot$) closer} compares memory-state distance $d(\cdot, A)$ vs.\ $d(\cdot, C)$ over groups with $d(A, C) > 0$ (mean cosine distance over shared valid tokens for perceptual buffers; edit distance over subgoal sequences or visited node paths for symbolic and graph states, so 74/92 for $B'$ indicates states closer to $A$ than to $C$; 92 groups for \tdsg{}, 72 for \texttt{GroundSG+QwenVL}). \textbf{(b)}~Completed-to-target counting ratios over episodes with valid counts (ascending-speed denominators: FS 39/40/40/40/40/38, FS w/o pert.\ 40/39/40/40/40/40, SMV 30/38/40/40/40/39; SMV all-40 ratio at $0.25\times$ is 0.69) with over/under counts out of 40, and \texttt{RouteStick} success (\%, 20 ep/speed).}
  \label{tab:app-probes-ab}
  \centering
  \footnotesize
  \setlength{\tabcolsep}{4pt}
  \resizebox{\textwidth}{!}{%
  \begin{tabular}{@{}lcccccc@{}}
    \toprule
    \multicolumn{7}{@{}l}{\textbf{(a) Past Equivalence ($A, B, B', C$; 100 groups across \texttt{PickXtimes} \& \texttt{SwingXtimes})}} \\
    \textbf{Model} & \textbf{A ($N-1$)} & \textbf{B (+wait)} & \textbf{B$'$ (+actions)} & \textbf{C ($N$)} & \textbf{Mem(B) closer} & \textbf{Mem(B$'$) closer} \\
    \midrule
    \texttt{FrameSamp+Modul} & 1 & 44 & 47 & 100 & C (100\%) & A (86\%) \\
    \quad $\llcorner$ w/o perturbed frames & 1 & 0 & 47 & 100 & A (100\%) & A (86\%) \\
    \texttt{SimpleMemVLA} & 0 & 0 & 2 & 100 & $-$ & $-$ \\
    \texttt{GroundSG+QwenVL} & 40 & 40 & 42 & 96 & A (100\%/72) & A (81\%/72) \\
    \textbf{\tdsg{} (Ours)} & \textbf{0} & \textbf{0} & \textbf{0} & \textbf{80} & \textbf{A (92/92)} & \textbf{A (74/92)} \\
    \texttt{GroundSG+Oracle} & 0 & 0 & 0 & 100 & A & A \\
    \midrule
    \multicolumn{7}{@{}l}{\textbf{(b) Speed-Scaling Counting Ratio (O/U out of 40 ep) \& \texttt{RouteStick} Success (\%, 20 ep/speed)}} \\
    \textbf{Model / Metric} & \textbf{$0.25\times$} & \textbf{$0.5\times$} & \textbf{$0.75\times$} & \textbf{$1\times$} & \textbf{$1.33\times$} & \textbf{$2\times$} \\
    \midrule
    \texttt{FrameSamp+Modul} ratio (O/U) & 0.37 (0/32) & 0.69 (0/23) & 0.89 (1/12) & 1.00 (2/2) & 1.01 (2/0) & 0.91 (12/7) \\
    \quad $\llcorner$ w/o perturbed frames & 0.99 (1/3) & 1.00 (1/1) & 1.02 (4/5) & 1.00 (2/2) & 0.98 (1/4) & 0.95 (1/6) \\
    \texttt{SimpleMemVLA} ratio (O/U) & 0.78 (5/15) & 0.91 (1/9) & 1.00 (1/2) & 1.00 (0/0) & 1.00 (0/0) & 1.00 (3/2) \\
    \texttt{RouteStick} SR (FS / SMV / Oracle) & 0 / 60 / 70 & 25 / 85 / 70 & 60 / 100 / 60 & 60 / 100 / 60 & 65 / 100 / 50 & 60 / 100 / 65 \\
    \bottomrule
  \end{tabular}}
\end{table}

\begin{table}[ht]
  \caption{\textbf{Mechanistic probe results for Figure~\ref{fig:analysis}(c)--(e).} In Panel (d), remaining episodes out of 100 (1 for $\times 0.5$, 5 for content swap) are unfinished or non-count failures.}
  \label{tab:app-probes-ce}
  \centering
  \footnotesize
  \setlength{\tabcolsep}{4.5pt}
  \resizebox{\textwidth}{!}{%
  \begin{tabular}{@{}lcccccc@{}}
    \toprule
    \multicolumn{7}{@{}l}{\textbf{(c) Clock-Only Policy (4 Counting tasks, 80 ep) \& (d) Timestamp / Content Edits (100 ep, \texttt{FrameSamp+Modul})}} \\
    \textbf{(c) Model} & \textbf{Std $1\times$} & \textbf{Slow $0.5\times$} & \textbf{Fast $2\times$} & \textbf{Gap Recov.} & \textbf{(d) Intervention} & \textbf{SR\% (Over / Under)} \\
    \midrule
    \pizero{} (no memory) & 22.5 & 23.8 & 22.5 & $-$ & Unedited & 94.0\% (2 / 4) \\
    \pizero{} + elapsed time & 65.0 & 12.5 & 32.5 & 103\% & Timestamps $\times 0.5$ & 40.0\% (52 / 7) \\
    \texttt{FrameSamp+Modul} & 63.8 & 30.0 & 36.3 & $-$ & Timestamps $\times 1.5$ & 61.0\% (1 / 38) \\
    & & & & & Spacing changed & 79.0\% (4 / 17) \\
    & & & & & Content swap (other demo) & 23.0\% (23 / 49) \\
    \midrule
    \multicolumn{7}{@{}l}{\textbf{(e) Buffer-Level Patches on 4 Counting Tasks (success rate \%, 20 ep/task)}} \\
    \textbf{Patch / Baseline} & \textbf{Std} & \textbf{Wait} & \textbf{Slow} & \textbf{Fast} & \textbf{Stut} & \textbf{Trade-Off} \\
    \midrule
    \texttt{FrameSamp+Modul} & 63.8 & 35.3 & 31.3 & 50.0 & 40.3 & Base \\
    \quad $\llcorner$ w/o time encoding (retrained) & 67.5 & 40.8 & 65.0 & 59.4 & 53.3 & Low on wait \\
    \quad $\llcorner$ w/ pause aug.\ (retrained) & 43.8 & 37.3 & 32.5 & 48.8 & 38.8 & Hurts std \\
    \quad $\llcorner$ w/ event re-indexing \citep{memclock} & 62.5 & 58.5 & 32.9 & 47.5 & 50.5 & Low on slow \\
    \texttt{GroundSG+QwenVL} / \texttt{MemER} & 43.8 / 43.8 & 44.8 / 46.5 & 38.3 / 38.3 & 34.4 / 49.4 & 37.5 / 44.3 & Stable, low std \\
    \texttt{GroundSG+Oracle} & 85.0 & 83.0 & 85.0 & 78.1 & 82.3 & Reference \\
    \bottomrule
  \end{tabular}}
\end{table}

\clearpage
\section{Training Details and Timing Diagnostics}
\label{app:method}

\paragraph{Architecture, Prompts, and Training.}
The \tdsg{} policy follows RoboMME's \texttt{FrameSamp+Modul} recipe atop \pizero{} (frozen SigLIP vision encoder, global batch 64, AdamW with gradient clipping 1.0, 10k linear warmup to $5\times 10^{-5}$, constant thereafter, EMA 0.999) trained on node tables extracted from all 1,600 demonstrations.
It trains for 80k steps with stopwatch inflation ($p = 0.5$, uniform draw in $[\Delta, 239]$ where 239 is the longest training node stay), then continues 10k steps with inflation disabled on the 457/5,820 nodes belonging to \texttt{StopCube} (all 357 nodes) and \texttt{PickHighlight}'s first node (100 nodes).
The \emph{Global Action Clock} control replaces the resetting stopwatch with cumulative executed action progress, trained with matched 80k+10k steps and aligned clock inflation.
During policy training, the first execution node ($E_1$) uses execution frame 0 while subsequent node snapshots sample within $[t_{\text{enter}}, \min(t_{\text{enter}}+16, t, t_{\text{end}})]$, and grounded coordinates receive RoboMME's Gaussian noise ($\sigma = 3.2$\,px, clipped at 8).
The judge (\texttt{Qwen3-VL-4B-Instruct}, LoRA rank 16, $\alpha = 32$ on all linear layers, vision encoder and projector frozen) trains 2 epochs (lr $2\times 10^{-4}$, 5\% warmup + cosine decay, batch 64, max 256 visual tokens/image, max 128 video frames, max length 8,192) on 74,753 samples from the 90-demo/task VLM training split (25,684 \texttt{stay}, 25,684 \texttt{forward}, 9,135 \texttt{back}, 10,350 grounding, 3,900 graph-writing).
Three structured prompts govern VLM inference:
(1)~the \emph{Graph Writer} receives $\ell$ together with opening video frames and the first execution frame on the 9 opening-video tasks, and only the instruction $\ell$ on the remaining 7 non-video tasks, outputting an ordered subgoal list with repetition counts and \texttt{@t<y,x>} or \texttt{now<y,x>} markers (SAM2.1 \texttt{hiera-large} propagates \texttt{@t<y,x>} to the last demonstration video frame, whereas \texttt{now<y,x>} is used directly);
(2)~the \emph{Coordinate Grounder} reads the subgoal prefix up to the entered node and corresponding entry snapshots to return \texttt{<y,x>} when coordinates are not pre-tracked; and
(3)~the \emph{Transition Judge} receives $(\ell, g_{k-1}, g_k, E_k, I_t)$ and outputs a token in $\{\texttt{forward}, \texttt{stay}, \texttt{back}\}$.

\paragraph{Additional Design Controls.}
\Cref{tab:app-design} details five additional design controls (27,200 rollouts across 17 conditions; the four-frame judge row is shared with \cref{tab:mitigation}b), including standard accuracy on the 9 opening-video tasks (180 episodes).

\begin{table}[ht]
  \caption{\textbf{Additional design controls on \tempo{}} (5,440 rollouts/row; Video $S$ averages the 9 opening-video tasks over 180 ep). $\Delta T, \Delta D$ are Variant minus \tdsg{} (pp, 95\% shared bootstrap CI).}
  \label{tab:app-design}
  \centering
  \scriptsize
  \setlength{\tabcolsep}{4pt}
  \resizebox{\textwidth}{!}{%
  \begin{tabular}{@{}lcccccc@{}}
    \toprule
    \textbf{Design Variant} & \textbf{Std $S$} & \textbf{Tempo $T$} & \textbf{Drop $D$} & \textbf{Video $S$ (9)} & \textbf{$\Delta T$ vs.\ \tdsg{} [95\% CI]} & \textbf{$\Delta D$ vs.\ \tdsg{} [95\% CI]} \\
    \midrule
    \textbf{\tdsg{} (Full)} & \textbf{65.94} & \textbf{64.39} & \textbf{$+1.54$} & \textbf{67.22} & $-$ & $-$ \\
    \tdsg{} (Recent four-frame judge) & 52.81 & 44.69 & $+8.13$ & 61.11 & $-19.71$ [$-22.13$, $-17.32$] & $+6.58$ [$+3.55$, $+9.65$] \\
    \tdsg{} w/o Demo Video & 45.94 & 45.33 & $+0.61$ & 32.22 & $-19.06$ [$-22.38$, $-15.59$] & $-0.94$ [$-3.93$, $+2.05$] \\
    \tdsg{} w/o Goal Coords & 40.00 & 40.39 & $-0.39$ & 31.67 & $-24.00$ [$-27.81$, $-20.18$] & $-1.93$ [$-4.55$, $+0.66$] \\
    \tdsg{} w/o Stopwatch Aug. & 62.81 & 63.63 & $-0.82$ & 64.44 & $-0.76$ [$-2.71$, $+1.21$] & $-2.36$ [$-5.04$, $+0.27$] \\
    \tdsg{} w/o Object Tracker & 60.00 & 59.59 & $+0.41$ & 56.67 & $-4.80$ [$-7.40$, $-2.17$] & $-1.13$ [$-1.86$, $-0.47$] \\
    \bottomrule
  \end{tabular}}
\end{table}

\paragraph{\texttt{StopCube} Breakdown and Validation Diagnostics.}
\Cref{tab:app-stopcube} details all 8 configurations on the 50 standard \texttt{StopCube} test episodes.
For cube pass period $L \in \{60, 80, 120\}$ and target pass $n$, the target step is $T = (n - 0.5)L$; using environment termination step $P$, normalized timing error is $\ell = \min(2|P-T|/L, 1)$ (with $\ell = 1$ for timeouts or $P \ge nL$).
Three validation diagnostics further examine the stopwatch, speed scaling, and continuous timing.
First, in a \emph{validation stopwatch clamping test} (environment-supplied graph position, 16 tasks $\times$ 50 ep), fixing the trained \tdsg{} stopwatch at 0 lowers the 15 non-\texttt{StopCube} tasks by $-2.13$ pp [$-4.19$, $-0.08$] (79.87\% to 77.73\%, $-2.38$ [$-4.34$, $-0.41$] across all 16 tasks) while increasing \texttt{StopCube} missed presses from 8 to 24/50 ($\Delta\ell = +0.155$ [$+0.059$, $+0.251$]); adding 32 steps yields $-0.13$ [$-2.18$, $+1.91$] on the 15 tasks.
Second, in \emph{validation $2\times$ speedup checks}, the rate of episodes with a first coordinate or transition error rises from 101/320 at $1\times$ to 124/320 at $2\times$ ($+7.19$ pp [2.38, 11.99]), and across 83 inspected validation episodes median end-effector command-to-actual tracking error $e$ is 6.44\,mm ($1\times$), 2.99\,mm ($0.5\times$), and 11.65\,mm ($2\times$, ratio 1.81), with 651/2,634 (24.7\%) of $2\times$ queries exceeding the 95th-percentile demonstration threshold $\tau = 22.35$\,mm vs.\ 106/2,050 (5.2\%) at $1\times$.
Third, in an \emph{offline remaining-step probe on \texttt{StopCube} memory features} (100 training demos; 10-fold outer, 5-fold inner CV repeated 5 times selecting ridge or RBF kernel ridge over 32-PC features at query $s+16$, CIs via period-stratified demo resampling), baseline $(k, E_k, I_{s+16})$ yields MAE 18.51 steps (22.77 / 13.22 / 19.84 for $L=60/80/120$ vs.\ 4/5/8-step windows; mean-guess 22.14).
A duplicate snapshot gives 18.59, adding prior-query frame $I_{s-16}$ yields 15.60 ($\Delta = -2.91$ [$-4.50$, $-1.40$], below a 4-step threshold), and supplying ground-truth period ($+L$) yields 1.84 (1.88 / 1.77 / 1.87).
Single-frame linear probes recover cube position ($R^2 = 0.983$, RMSE 2.74\,cm) but not motion direction (62.0\% vs.\ 58.5\% majority), showing that neither readout recovers remaining steps within the press window from stored features alone.

\begin{table}[ht]
  \caption{\textbf{Full \texttt{StopCube} timing breakdown on 50 standard test episodes.} Counts sum to 50; last three columns show successes within each cube speed tier ($L=60/80/120$ steps; denominators 12, 22, 16).}
  \label{tab:app-stopcube}
  \centering
  \scriptsize
  \setlength{\tabcolsep}{4.5pt}
  \resizebox{\textwidth}{!}{%
  \begin{tabular}{@{}lcccccccc@{}}
    \toprule
    \textbf{Configuration} & \textbf{Success} & \textbf{Early} & \textbf{Late} & \textbf{No-Press/Lim} & \textbf{Mean $\ell$ ($\downarrow$)} & \textbf{$L=60$ (/12)} & \textbf{$L=80$ (/22)} & \textbf{$L=120$ (/16)} \\
    \midrule
    \textbf{\tdsg{} (Full)} & 4 & 21 & 5 & 20 & 0.692 & 0 & 3 & 1 \\
    \tdsg{} w/o Stopwatch & 6 & 13 & 2 & 29 & 0.771 & 1 & 0 & 5 \\
    \tdsg{} + Global Action Clock & 4 & 15 & 6 & 25 & 0.791 & 0 & 0 & 4 \\
    \texttt{FrameSamp+Modul} (ref.) & 22 & 13 & 11 & 4 & 0.313 & 3 & 11 & 8 \\
    \tdsg{} w/o Subgoal Text & 10 & 11 & 1 & 28 & 0.731 & 1 & 2 & 7 \\
    \tdsg{} (Current-Frame Judge) & 2 & 10 & 4 & 34 & 0.793 & 0 & 2 & 0 \\
    \tdsg{} w/o Node Snapshots & 7 & 13 & 10 & 20 & 0.659 & 2 & 1 & 4 \\
    \tdsg{} (Time-Indexed Snapshots) & 6 & 17 & 6 & 21 & 0.676 & 0 & 2 & 4 \\
    \bottomrule
  \end{tabular}}
\end{table}

\section{Standard RoboMME Context and Inference Compute}
\label{app:cost}

\Cref{tab:app-leaderboard} places \tdsg{} alongside selected results on RoboMME's 800-episode standard split, and \cref{tab:app-compute} reports measured per-call VLM latency (RTX PRO 5000 GPU) and estimated per-episode FLOPs.
On the standard 320 episodes, full \tdsg{} invokes \texttt{Qwen3-VL-4B} 9,333 times (29.17 calls/episode: 1.00 graph-write averaging 2,423.8\,ms, 2.06 coordinate groundings averaging 524.5\,ms, and 26.11 judge calls averaging 75.3\,ms; mean 187.47\,ms/call, median 68.10\,ms/call, cumulative 5.47\,s/episode of VLM time excluding policy and simulation).
Total estimated compute is 319.56 TFLOPs/episode (policy 83.92, memory visual encoding 137.16, VLM 98.48, or $4.73\times$ \pizero{}'s 67.62 TFLOPs), excluding SAM2.1 (135 tracking requests across 100 of 180 video episodes).

\begin{table}[ht]
  \caption{\textbf{Selected results on the standard RoboMME split (800 episodes).} Left block shares the \pizero{} backbone (published numbers from \citealp{robomme,t2mem} plus local runs); right block lists open-weight models and references (author-reported values for \texttt{SimpleMemVLA} 706/800 and \texttt{GR-SAC} 711/800; official leaderboard re-evaluations report 87.80\% and 87.94\%, respectively; closed-API agentic harnesses omitted) from \citet{robomme,robommeleaderboard,ponderpounce,simplememvla,grsac}.}
  \label{tab:app-leaderboard}
  \centering
  \scriptsize
  \setlength{\tabcolsep}{4.0pt}
  \resizebox{\textwidth}{!}{%
  \begin{tabular}{@{}lccccc|lccccc@{}}
    \toprule
    \textbf{Same \pizero{} Backbone} & \textbf{Cnt} & \textbf{Prm} & \textbf{Ref} & \textbf{Imi} & \textbf{Avg} & \textbf{Other Backbones / Ref.} & \textbf{Cnt} & \textbf{Prm} & \textbf{Ref} & \textbf{Imi} & \textbf{Avg} \\
    \midrule
    \pizero{} (no mem., pub.) & 28.8 & 17.0 & 17.2 & 8.8 & 17.93 & \texttt{SAM2Act+} \citep{sam2act} & 35.3 & 26.0 & 16.8 & 7.3 & 21.37 \\
    \pizero{} w/ past actions (pub.) & 29.1 & 22.8 & 15.9 & 11.2 & 19.73 & \texttt{PonderPounce} ($\approx$13.6B) & 74.7 & 62.8 & 72.2 & 33.7 & 60.83 \\
    \texttt{RMT+Modul} (pub.) & 34.1 & 15.8 & 21.1 & 9.7 & 20.17 & \texttt{SimpleMemVLA} (5.71B, auth.) & 91.5 & 96.0 & 82.5 & 83.0 & 88.25 \\
    \texttt{TTT+Expert} (pub.) & 36.0 & 22.9 & 19.7 & 10.8 & 22.35 & \texttt{GR-SAC} (auth.)$^*$ & 91.5 & 96.0 & 82.0 & 86.0 & 88.88 \\
    \texttt{SimpleSG+QwenVL} (pub.) & 44.6 & 19.6 & 25.2 & 26.6 & 29.00 & \texttt{GroundSG+Oracle} (pub.) & 83.9 & 93.3 & 95.2 & 64.0 & 84.08 \\
    \texttt{GroundSG+QwenVL} (pub.) & 38.0 & 39.3 & 31.6 & 21.9 & 32.70 & Human (reference) & 88.5 & 91.0 & 93.0 & 89.5 & 90.50 \\
    \texttt{TokenDrop+Modul} (pub.) & 52.3 & 26.8 & 34.7 & 38.3 & 38.04 & \multicolumn{6}{l}{\emph{$^*$Official leaderboard notes test-set checkpoint selection.}} \\
    \texttt{MemER} (pub.) & 48.8 & 53.2 & 38.0 & 29.5 & 42.38 & \multicolumn{6}{l}{\emph{\texttt{PonderPounce} size from RoboMME leaderboard (13.57B).}} \\
    \texttt{FrameSamp+Modul} (pub.) & 65.2 & 25.1 & 36.3 & 51.4 & 44.51 & \multicolumn{6}{l}{\emph{Published rows include multi-run means; local runs single-seed.}} \\
    \texttt{T}$^2$\texttt{Mem} (pub.) & 78.2 & 49.2 & 38.7 & 61.3 & 56.83 & & & & & & \\
    \cmidrule(r){1-6}
    \texttt{FrameSamp+Modul} (repro.) & 69.0 & 27.0 & 36.5 & 53.0 & 46.38 & & & & & & \\
    \textbf{\tdsg{} (Ours)} & \textbf{66.0} & \textbf{78.0} & \textbf{80.5} & \textbf{44.0} & \textbf{67.13} & & & & & & \\
    \bottomrule
  \end{tabular}}
\end{table}

\begin{table}[ht]
  \caption{\textbf{Inference VLM queries, per-call latency, and estimated compute} (standard 320 episodes; RTX PRO 5000 GPU). Compute sums policy passes, memory visual encoding, and VLM FLOPs relative to \pizero{} (67.62 TFLOPs/ep); \texttt{GroundSG+QwenVL} VLM FLOPs are estimated, \texttt{MemER} FLOPs average 319 episodes, and \tdsg{} excludes SAM2.1 tracking.}
  \label{tab:app-compute}
  \centering
  \scriptsize
  \setlength{\tabcolsep}{4.5pt}
  \resizebox{\textwidth}{!}{%
  \begin{tabular}{@{}lcccc@{}}
    \toprule
    \textbf{Model} & \textbf{VLM Calls / Ep} & \textbf{Mean Latency / Call (ms)} & \textbf{Total TFLOPs / Ep} & \textbf{Relative Compute ($\pizero=1$)} \\
    \midrule
    \pizero{} (no memory) & 0 & $-$ & 67.6 & 1.00$\times$ \\
    \texttt{FrameSamp+Modul} & 0 & $-$ & 160 & 2.36$\times$ \\
    \texttt{GroundSG+QwenVL} & 23.1 & 634 & 190 & 2.81$\times$ \\
    \texttt{MemER} (319 ep for FLOPs) & 24.3 & 1,049 & 379 & 5.60$\times$ \\
    \textbf{\tdsg{} (Ours)} & \textbf{29.17} & \textbf{187.47} (med.\ 68.10) & \textbf{319.6} (excl.\ SAM2.1) & \textbf{4.73$\times$} \\
    \bottomrule
  \end{tabular}}
\end{table}

\section{Sensitivity Analyses}
\label{app:sensitivity}

These descriptive analyses use the same evaluation runs as the main tables without changing primary results.

\paragraph{Leave-one-task-out stability.}
Dropping any single task keeps the drop-reduction advantage $D(\texttt{FS}) - D(\tdsg)$ in $[8.75, 11.90]$ pp, with all 16 bootstrap intervals excluding zero (9.44 [5.92, 13.08] pp without \texttt{StopCube}).
For \emph{Global Action Clock} minus \tdsg{}, $\Delta D$ ranges over $[-3.94, -1.81]$ pp with 6/16 single-task exclusions containing zero (\texttt{PickXtimes}, \texttt{SwingXtimes}, \texttt{ButtonUnmaskSwap}, \texttt{PickHighlight}, \texttt{MoveCube}, \texttt{PatternLock}).

\paragraph{Bidirectional flips and common-success subset.}
Net drop aggregates two-way flips: \tdsg{} shows 253/3,376 pass-to-fail and 174 fail-to-pass transitions (66/211 standard successes fail on $\ge 1$ condition), whereas \texttt{FrameSamp+Modul} shows 841/2,256 pass-to-fail and 216 fail-to-pass transitions (123/141 fail on $\ge 1$).
On the 110 episodes solved by both models under standard tempo, mean perturbed success is 93.92\% for \tdsg{}, 67.33\% for \texttt{FrameSamp+Modul}, and 89.83\% for \texttt{FrameSamp+Modul} without perturbed frames.

\paragraph{Planned versus realized waiting.}
Across the 1,600 waiting episodes (5 levels $\times$ 320), early termination prevented holds from firing completely in some rollouts: \tdsg{} experienced 1,355 full, 80 partial, and 165 untriggered holds, versus 1,071 full, 269 partial, and 260 untriggered holds for \texttt{FrameSamp+Modul}.
On the conditional subset of 1,270 pairs where waiting occurred in both models, waiting drop is 1.42 pp for \tdsg{} versus 15.83 pp for \texttt{FrameSamp+Modul}.

\paragraph{Swap-count breakdown.}
On \texttt{ButtonUnmaskSwap} (reconstructed from episode seeds and difficulty rules), standard \tdsg{} solves 5/19 single-swap and 8/31 multi-swap episodes.

\end{document}